\documentclass[11pt]{article}
\pdfoutput=1

\usepackage{arxiv}
\usepackage[authoryear]{natbib}

\newcommand{\project}{Axolotl}
\usepackage{hyperref}
\usepackage{url}
\usepackage{graphicx} 
\usepackage{booktabs}
\usepackage[most]{tcolorbox}
\usepackage{tabularx}

\usepackage{amsmath}
\usepackage{amssymb}
\usepackage{amsthm}
\usepackage{amsfonts}
\usepackage{mathtools}

\usepackage{array}
\usepackage{multirow}
\usepackage{threeparttable}
\usepackage{fontawesome5}
\usepackage[capitalize,noabbrev]{cleveref}
\usepackage{caption}

\usepackage{array}
\usepackage{listings}
\usepackage{xcolor}
\usepackage{textcomp}

\usepackage{tikz}
\usepackage{pgfplots}
\usepgfplotslibrary{groupplots}
\usetikzlibrary{matrix,calc,patterns,patterns.meta,shapes.geometric}
\pgfplotsset{compat=1.18}

\definecolor{score1}{RGB}{190,20,38}
\definecolor{score2}{RGB}{244,96,58}
\definecolor{score3}{RGB}{251,190,105}
\definecolor{score4}{RGB}{255,249,177}
\definecolor{score5}{RGB}{183,223,111}
\definecolor{score6}{RGB}{94,184,96}
\definecolor{score7}{RGB}{10,137,70}

\definecolor{gemininoweathercolor}{RGB}{120,170,165}
\definecolor{geministatscolor}{RGB}{240,125,135}
\definecolor{noweather_zeroshotcolor}{RGB}{176,185,187}
\definecolor{stats_zeroshotcolor}{RGB}{116,15,17}
\definecolor{noweathercolor}{RGB}{32,121,116}
\definecolor{gridcolor}{RGB}{234,184,77}
\definecolor{statscolor}{RGB}{228,20,48}
\definecolor{latentcolor}{RGB}{51,123,209}

\definecolor{promptbackground}{RGB}{247,247,247}
\definecolor{promptborder}{RGB}{180,180,180}

\definecolor{matchedblue}{RGB}{0,114,178}
\definecolor{mismatchedred}{RGB}{232,72,72}

\definecolor{mplblue}{RGB}{0,114,178}
\definecolor{mplorange}{RGB}{213,94,0}

\definecolor{tempcolor}{RGB}{200,55,55}
\definecolor{pressurecolor}{RGB}{201,128,20}
\definecolor{humiditycolor}{RGB}{52,110,185}
\definecolor{windcolor}{RGB}{100,100,100}

\newcommand{\weatherlabel}[3]{%
    \tcbox[
        on line,
        colback=#1!20!white,
        colframe=#1,
        boxrule=0.7pt,
        leftrule=2.2pt,
        arc=3pt,
        left=4pt,
        right=4pt,
        top=2pt,
        bottom=2pt,
        boxsep=1pt
    ]{%
        \textcolor{#1}{\small #2}\hspace{3pt}%
        \textcolor{#1}{\textbf{\textit{#3}}}%
    }%
}

\newtcblisting[
  auto counter,
  number within=section
]{promptbox}[1][]{
  enhanced,
  breakable,
  listing only,
  listing options={
    basicstyle=\ttfamily\small,
    breaklines=true,
    breakatwhitespace=true,
    breakautoindent=false,
    breakindent=0pt,
    columns=fullflexible,
    basewidth=0.5em,
    keepspaces=true,
    showstringspaces=false,
    upquote=true,
    literate={"}{{\char`\"}}1
  },
  colback=promptbackground,
  colframe=promptborder,
  boxrule=0.5pt,
  arc=1mm,
  left=1.5mm,
  right=1.5mm,
  top=1.5mm,
  bottom=1.5mm,
  before skip=6pt,
  after skip=6pt,
  title={Prompt~\thetcbcounter},
  #1
}

\usepackage{gensymb}

\definecolor{mcqgreen}{RGB}{58,128,84}
\definecolor{mcqgreenlight}{RGB}{238,248,241}

\definecolor{mcqblue}{RGB}{51,123,209}
\definecolor{mcqbluelight}{RGB}{239,246,253}

\definecolor{mcqgray}{RGB}{95,95,95}
\definecolor{mcqgraylight}{RGB}{246,246,246}

\definecolor{mcqred}{RGB}{205,75,85}
\definecolor{mcqredlight}{RGB}{253,242,243}

\newcommand{\optionbadge}[2]{%
    \tcbox[
        on line,
        boxrule=0.7pt,
        arc=1.5mm,
        left=2.5pt,
        right=2.5pt,
        top=1pt,
        bottom=1pt,
        colframe=#1,
        colback=#1!8,
        fontupper=\bfseries
    ]{#2}%
}

\usepackage{siunitx}
\newcommand{\blockcomment}[1]{}

\title{\project{}: Generation of Area Forecast Discussions From AI Weather Models}

\author{
    Aristeidis Panos\thanks{Equal contribution. Correspondence to: \texttt{ap2313@cam.ac.uk} \& \texttt{jfb54@cam.ac.uk}} \\
	University of Cambridge \\
	\And
	John Bronskill\footnotemark[1] \\
	University of Cambridge \\
	\And
	Rupert Menneer \\
	University of Cambridge \\
    \And
	Cristiana Diaconu \\
	University of Cambridge \\
	\And
	Aliaksandra Shysheya\thanks{Current affiliation: Google DeepMind} \\
	University of Cambridge \\
    \And
	Katherine Collins \\
	University of Cambridge, MIT  \\
    \And
	Shoaib Ahmed Siddiqui \footnotemark[2]\\
	University of Cambridge \\
    \And
    Ryan S.Y. Chan \\
	University of Cambridge \\
    \And
	Wessel Bruinsma \\
	University of Cambridge \\
    \And
	Will Tebbutt \\
	University of Cambridge \\
    \And
	Anna Allen \\
	University of Cambridge \\
    \And
    Jonathan Weyn \\
	Microsoft \\
    \And
    Miri Zilka \\
	University of Cambridge \\
    \And
	Richard E. Turner \\
	University of Cambridge \\
}

\renewcommand{\headeright}{}

\renewcommand{\shorttitle}{\project{}: Generation of Area Forecast Discussions From AI Weather Models}

\begin{document}
\maketitle

\begin{abstract}
AI weather models produce increasingly high-dimensional forecasts spanning many variables, atmospheric levels, locations, and lead times.
For downstream use, these numerical forecasts often need to be interpreted and transformed into concise, application-relevant information such as area forecast discussions (AFDs).
Large language models (LLMs) provide a natural mechanism for this transformation, but require an effective means to connect to the rich forecast state produced by the weather model.
We introduce \project{}, a parameter-efficient framework that connects an AI weather model to an LLM through the weather model's internal latent state.
Latent forecast embeddings for the region of interest are projected into the LLM's input embedding space and processed alongside the text prompt.
Both model backbones remain frozen, with only lightweight projection and adaptation parameters learned.
We compare this latent interface with alternatives based on text summaries of selected variables and the native gridded spatial fields output by weather models.
We train and evaluate our system using more than $800{,}000$ paired weather states and forecast targets derived from National Weather Service Area Forecast Discussions.
The latent interface achieves the strongest aggregate performance on a multiple-choice meteorological interpretation task, outperforming a frontier model by a margin of $21.8$ percentage points.
It also performs strongly on open-ended forecast generation where nearly $60\%$ of the generated forecasts receive a score of 6 or 7 on a seven-point scale from an LLM-as-a-judge, while a novel learned weather-state–text evaluator classifies $93.6\%$ of the generations as consistent with the provided weather state.

\end{abstract}

\section{Introduction}
\label{sec:introduction}
%
AI weather models are rapidly changing how the future state of the atmosphere and wider Earth system can be predicted
\citep{pathak2022fourcastnet,bi2023pangu,lam2023graphcast,chen2023fuxi,chen2023fengwu,kochkov2024neuralgcm,lang2024aifs,bodnar2025foundation,price2025gencast,allen2025aardvark,weathernext3}.
The output of most of these forecasting systems is a high-dimensional numerical forecast: a collection of gridded fields describing the predicted evolution of the atmosphere.
For many applications, this numerical state is an intermediate representation in a longer information-processing pipeline rather than the final product.
Meteorologists produce \emph{area forecast discussions (AFDs)} that explain atmospheric conditions and their evolution; public agencies issue warnings and impact assessments; and users in sectors such as agriculture, energy, transport and health require information tailored to a particular location, decision or audience.
A key output of many practical pipelines is therefore textual, ranging from technical meteorological analysis to warnings, decision support and personalized forecasts.

AI-based weather forecasting presents an opportunity: the forecasting model can be connected directly to other AI systems for these downstream tasks.
Large language models (LLMs) provide a particularly natural conduit for applications whose output is text.
Their ability to reason with natural language and draw on broad pretrained knowledge creates the possibility of systems that translate numerical Earth-system predictions into regional forecasts, answer questions interactively about predicted conditions, explain the physical trends underlying a forecast, describe potential impacts, or generate information tailored to a particular user or decision.
Moreover, learning the coupling could also reduce the engineering and computational cost of constructing many separate downstream products, avoid information bottlenecks introduced by hand-designed intermediate representations, and allow the same underlying forecast to support many different queries and users.
This opportunity is particularly timely because weather forecasts are becoming increasingly information-rich, with higher spatial, temporal, and vertical resolution, more variables, and larger ensembles. LLM integration offers one path forward for transforming this complex information for end users.

Area forecast discussions (AFDs) provide an attractive test bed for connecting AI weather models to language models: they are publicly available at scale and contain expert interpretations of regional weather, synthesizing information across atmospheric variables, spatial scales and time, including explanations of the physical processes driving predicted conditions. Producing such discussions is a challenging, practically relevant task that requires identifying and integrating different forecast aspects depending on the meteorological situation, while also serving as a proxy for broader applications that extract complex, context-dependent information from numerical predictions and communicate it in natural language.

The first technical challenge this paper addresses is how to communicate the rich information produced by an AI weather model to an LLM. Different downstream tasks, and even different meteorological situations within the same task, may require information from different atmospheric variables, spatial locations, and times. An interface based on hand-selected variables and statistics therefore risks discarding relevant information or requiring substantial task-specific engineering. Instead, we investigate a direct interface through the weather model's learned latent representation, allowing the LLM to learn which aspects of the forecast state are relevant without requiring them to be specified in advance.

The second technical challenge addressed in this paper is evaluation. While the ability of an interface to communicate meteorological information can be tested in controlled tasks, evaluating open-ended forecast generation is considerably harder.
Open-ended forecast text does not generally have a unique correct realization: two forecasts may communicate the same meteorological information in very different ways.
Simple text-overlap metrics therefore provide only limited evidence that a generated forecast faithfully represents the supplied weather state.
Evaluation by expert meteorologists is crucial, but expensive, hard to perform at scale, and difficult to make fully reproducible.
Useful evaluation of these systems therefore requires methods that can separately test whether the interface communicates meteorologically relevant information and whether freely generated text remains consistent with the underlying forecast state.

To address these challenges, we introduce Axolotl, a parameter-efficient framework that connects the latent representation of a pretrained AI weather model directly to an LLM for regional meteorological interpretation and forecast generation.
We compare this learned interface with alternatives based on selected numerical forecast fields and textual summaries, using a large dataset derived from expert-written AFDs.
We evaluate the interfaces through both controlled multiple-choice questions and open-ended forecast generation, including tests of generalization to future years and previously unseen regions.
We also introduce a learned weather-state–-text consistency discriminator to complement conventional LLM-based evaluation.
Our main contributions are as follows:
\begin{itemize}

\item We introduce \project{}, a parameter-efficient framework for directly coupling the internal representation of an AI weather model to an LLM, enabling regional weather reasoning and natural-language forecast generation.
\item We construct a large benchmark containing more than $800{,}000$ paired AI-weather-model states and AFD targets spanning ten forecast regions over 2007--2022, and develop a multiple-choice evaluation task alongside an open-ended forecast-generation task.
We compare three distinct weather-model--LLM interfaces (text summaries, decoded gridded fields, and latents) against zero-shot and no-weather controls, under both temporal and geographic generalization. Additionally, we find that a frontier LLM performs worse than a fine-tuned small open-weight LLM.
\item We introduce a novel weather-state--text consistency discriminator to judge the quality of generated forecasts.
\item We show that latent conditioning provides the strongest aggregate performance: $85.0\%$ accuracy on a multiple-choice meteorological interpretation task for a held-out year and $80.6\%$ on unseen regions, with $59.0\%$ of open-ended generations receiving LLM-judge scores of 6--7 on a seven-point scale and $93.6\%$ classified as consistent with the supplied weather state by the consistency discriminator.
\end{itemize}

\section{Method}
\label{sec:method}
\begin{figure}[t]
  \centering
  \includegraphics[width=1.0\textwidth]{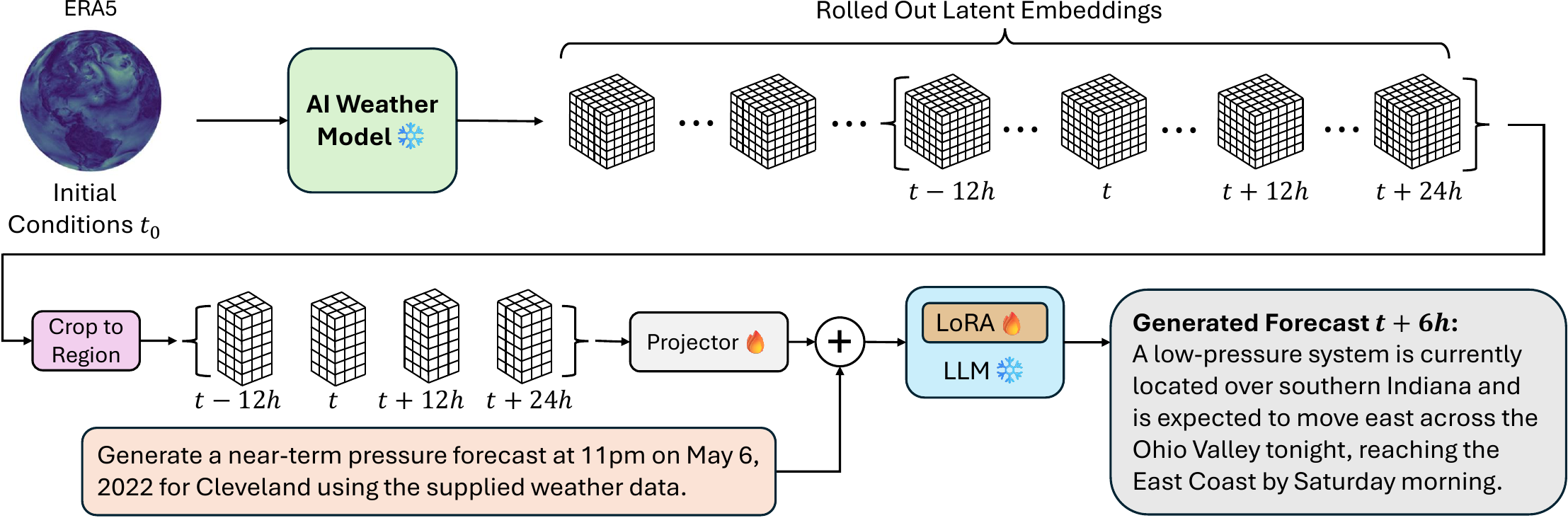}
  \caption{\textbf{\project{} System}. From a set of ERA5 initial conditions, an AI weather model generates a set of global forecasts in the form of latent embeddings at four time points that have been rolled out between 1 and 7 days. The latents are then cropped to the region of interest and projected into the LLM prompt along with query text that contains the time, location, and variable for which to generate a forecast. The LLM then outputs the forecast discussion as text. Note that $t$ denotes the current time, the snowflake indicates that the network weights are frozen, while the flame indicates that the weights are learned.}
  \label{fig:system}
\end{figure}
This section details the \project{} system depicted in \cref{fig:system}, including the data used and the network architecture.
\subsection{Data}
\paragraph{Ground-Truth Area Forecast Discussions (AFDs).}
Training \project{} to generate area forecast discussions requires a dataset consisting of AI weather forecasts (inputs) and corresponding textual descriptions (targets).
Ideally, one would have a large historical corpus of expert-written retrospective descriptions of the realized atmospheric state. Such a corpus would provide ground-truth descriptions of the weather, which could then be paired with forecasts made one or more days earlier and used for training.
Such datasets are not generally available at scale.
We therefore use the \textit{near-term} sections of National Weather Service Area Forecast Discussions, which detail the weather expected over the next six hours, as a proxy for ground truth.
AFDs are particularly useful because they combine numerical information with qualitative descriptions and explanations of the meteorological processes underlying the forecast.
Their near-term sections are written close to the target valid time and are strongly informed by current observations and the immediate evolution of the atmosphere.
They therefore provide a practical proxy for the contemporaneous expert descriptions of the weather state that we would ideally use, while being available in large quantities over many years.

Importantly, the lead time of the weather-model input need not match the short forecast horizon of the textual target.
A weather-model state may have been produced by rolling the model forward one or more days from an earlier initialization, while the corresponding AFD is written close to the valid time.
We can therefore use these near-term descriptions as targets for learning to translate weather-model predictions made at lead times of several days.
Again, we stress that the AFD remains a forecast rather than a direct observation of realized weather, but its short lead time makes it a practical and accurate large-scale proxy for the retrospective descriptions we would ideally use.

For the ground-truth targets, we download and collect meteorologist-authored AFDs from the Iowa Environmental Mesonet \citep{iowa2026mesonet} for a set of ten regions $\mathcal{R}$ (refer to \cref{tbl:region_list} for  a list) in the United States and for the years 2007--2022.
From each AFD, we extract only the text in the ``NEAR TERM'' section, which details the weather expected over the next six hours.
In order to standardize the content of the AFDs, we then prompt Gemini-2.5-Flash~\citep{gemini_2_5_flash} to summarize the extracted near-term AFD text into information about four variables: $\mathcal{V}=\{\text{temperature}, \text{pressure}, \text{humidity}, \text{wind}\}$. Refer to Appendix~\ref{app:summarization_prompt} for the prompt used and an example of the summarization.
We use the variable summaries as the ground truth during training and evaluation.
Pairing these targets with corresponding rolled-out predictions from the AI weather model produces more than $800{,}000$ training and test data points.

\begin{table}[!ht]
    \centering
    \begin{threeparttable}
        \caption{Characteristics of the datasets used for the MCQ and Generation tasks. $\dagger$ indicates that the regions used are OKX, HUN, APX, MHX, RLX, CLE, and BTV.}
        \label{tbl:dataset_stats}
        \begin{tabular}{
            l
            c
            c
            S[table-format=6.0]
            S[table-format=6.0]
        }
            \toprule 
            \multirow{2}{*}{\textbf{Split}} &
            \multirow{2}{*}{\textbf{Years}} &
            \multirow{2}{*}{\textbf{Regions}} &
            \multicolumn{2}{c}{\textbf{Samples}} \\
            \cmidrule(lr){4-5}
            & & &
            \multicolumn{1}{c}{\textbf{MCQ}} &
            \multicolumn{1}{c}{\textbf{Generation}} \\
            \midrule
            Train               & 2007--2020 & $\dagger$     & 675475 & 720753 \\
            Validation          & 2021       & $\dagger$     &   4078 & 4457  \\
            Test (time split)   & 2022       & $\dagger$     &  69409 & 71644  \\
            Test (region split) & 2021--2022 & JAX, CAR, IND & 21690  & 22983 \\
            \bottomrule
        \end{tabular}
    \end{threeparttable}
\end{table}
\paragraph{Dataset splits.}
We construct weather-state inputs paired with text-based variable forecast summaries over the period 2007--2022.
The training split contains examples from 2007--2020, the validation split contains examples from 2021, and the time-generalization test split contains examples from 2022.
These three splits contain data from seven forecast regions: OKX, HUN, APX, MHX, RLX, CLE, and BTV.
To evaluate generalization across regions, we additionally construct a region-generalization test set containing examples from JAX, CAR, and IND for the years 2021 and 2022.
No examples from these three regions are used during training or validation.
The characteristics of the datasets used for both the MCQ and generation tasks are shown in~\cref{tbl:dataset_stats}.
\paragraph{Weather State.}
In this work, we instantiate the AI weather model with Aurora
\citep{bodnar2025foundation}, a pretrained foundation model for weather forecasting. We use Aurora to generate weather forecasts for each of the ten regions $\mathcal{R}$ over the years 2007--2022, rolled forward by 1, 3, 5, and 7 days.
Unless stated otherwise, references to the weather model in our experiments will refer to Aurora. We note that \project{} is not specific to Aurora as it can be used with other AI weather models with suitable forecast outputs or internal representations.
The weather model is initialized with ERA5~\citep{hersbach2020era5} reanalysis data at $0.25$ degrees. 
Since area forecast discussions describe how the weather evolves over a period of time, rather than an instantaneous snapshot, we require forecasts for multiple time points as input into the system.
To align with the time of a ground-truth variable summary, and allow the system to discern temporal changes in a forecast, for each example time point $t$, we train and evaluate on generated forecasts at $\mathcal{T}_t=\{t-12, t, t+12, t+24\}$ hours.
We generate forecasts for $\mathcal{T}_t$ as follows: for each $d \in \{1,3,5,7\}$, initialize the AI weather model at $d$ days before $t-12$ hours and autoregressively roll it out in 6-hour steps for $d$ days, and then an additional 36 hours of rollout to capture predictions at times $t$, $t+12$, and $t+24$ hours.  

\project{} supports three configurations of the weather state for coupling to the LLM: text-based variable forecast summaries of the mean of the gridded variables that discard variation across the forecast region (\emph{Statistics}); a predefined set of 2D gridded weather variables output from the AI weather model (\emph{Gridded}); as well as latent embeddings extracted from the AI weather model prior to decoding into gridded variables, which as a result contain the complete weather state generated by the model (\emph{Latents}).
These weather states allow us to ask whether communicating through the weather model's internal representation provides a superior performing alternative to interfaces based on explicitly selected variables.
Refer to Appendix~\ref{app:weather_state_details} for further details of the weather-state configurations.
\subsection{Network Architecture}
Our approach trains a single multi-task model across multiple regions, enabling transfer to held-out regions with limited or no training data.
For a given time $t$, the AI weather model produces forecasts at all times in $\mathcal{T}_t$. These forecasts can be represented either as gridded physical variables or as latent embeddings.
The gridded outputs are cropped to a $4\degree \times 4\degree$ region of interest, providing local atmospheric context for the target region.
An analogous crop can be applied to Aurora's latent representation just before the decoder because its latent tensor retains an explicit spatial organization: Aurora's encoder and decoder operate locally, so each position in the latent grid corresponds to a geographical neighborhood in the decoded latitude--longitude grid.
We therefore select latent grid positions that correspond to the same $4\degree \times 4\degree$ region while retaining all atmospheric-level and feature dimensions.
More generally, spatially organized latent representations are common in grid-based AI weather models that must decode their internal states back onto geographically indexed output grids, although the precise mapping and cropping procedure are architecture-dependent.
The cropped gridded data or latent embeddings are then mapped into the LLM prompt via a lightweight projector with a single linear layer, preceded and followed by RMS normalization~\citep{zhang2019root}.
The projected vectors replace the embeddings of designated placeholder tokens in the LLM prompt.
For the \emph{Statistics} configuration, each variable is represented by its spatial mean at each input time and integrated directly into the LLM prompt as text.
The LLM, which in this work is  Gemma-4-E4B-it~\citep{deepmind2026gemma4}, is then prompted to generate a near-term forecast for a selected region $r \in \mathcal{R}$ and time $t$ using weather data in the form of \emph{Statistics}, \emph{Gridded}, or \emph{Latents}.
Sample prompts are provided in Appendix~\ref{app:prompts}.
The only learnable parameters are the LoRA weights in the otherwise frozen LLM and, where applicable, the lightweight projector.
Consequently, fewer than $0.5\%$ of the LLM's parameters are trainable in our experiments.

\section{Related Work}\label{sec:related_work}

Automatically turning numerical weather predictions into text has a long history, and progress in both LLMs and AI weather models has renewed interest in the problem.
We organize prior work by the weather state interface to the text generator: through hand-engineered or serialized summaries, through rendered or gridded fields processed by a vision encoder, or through learned embeddings taken from a weather model.
\subsection{Rule-based and statistical forecast text generation}
\citet{glahn1979computer} described one of the earliest operational systems for the U.S. National Weather Service that automated the production of public weather forecasts in tabular format as well as in natural language with a variable degree of complexity.
FoG~\citep{goldberg1994} converts weather maps into forecast text using rules and natural language generation for Environment Canada.
SCRIBE~\citep{verret1997scribe} produced bilingual public forecasts from matrices of weather elements produced at approximately 600 points across Canada.
\citet{reiter2005} built the SUMTIME-MOUSAM weather-forecast generator to use consistent data-to-word rules, avoiding words used by only a few people and words interpreted differently by different people.
\citet{belz2008} used probabilistic generation-space methods to create weather forecast generators that produced outputs that were judged to have higher quality than forecasts written by experts.
GALiWeather~\citep{ramossoto2015} used fuzzy linguistic descriptions to produce short-term textual forecasts for 315 municipalities in Galicia from operational prediction data.
In the natural language processing community, the WeatherGov corpus~\citep{liang2009}, which aligns weather forecast text with the underlying forecast records, became a standard data-to-text benchmark and supported both probabilistic \citep{angeli2010} and neural encoder--aligner--decoder \citep{mei2016} generators.
Common to these approaches is that the input is a small, preselected set of variables at points or over regions, and the content-selection logic must be designed or learned for that representation. They are the conceptual predecessors of the \textit{Statistics} interface described in~\cref{sec:method}.

\subsection{Language models operating on serialized forecast data}

A natural modern replacement for hand-written realization rules is to serialize forecast data as text and prompt an LLM, in a similar fashion to our \emph{Statistics} baseline.
\citet{gordon2024using} and \citet{gordon2026can} describe a system that queries a service providing weather forecast data as structured text \citep{openmeteo2026}, cleans and formats the retrieved data, and prompts a frontier LLM to write a human-friendly forecast.
The Hierarchical AI-Meteorologist \citep{sukhorukov2025} serializes hourly point forecasts together with 6-hourly and daily aggregates and climatological normals, and asks an LLM agent to produce a narrative accompanied by summary keywords and a table-grounded evidence block intended to make the report verifiable; the system relies entirely on in-context prompting without task-specific training and is demonstrated through case studies.

AFDBench \citep{singh2026afdbench} is closest to our work in its target. It serializes a single 6-hour forecast timestep from WeatherNext 2 as structured JSON, covering surface temperature, wind, humidity, pressure and precipitation together with 850- and 500-hPa temperature and wind and 1000–500-hPa thickness, and asks an LLM to write the complete AFD. Its benchmark pairs 7,732 expert-written discussions from 13 National Weather Service (NWS) offices, collected between January and April 2026, with the corresponding forecast inputs, and holds out two offices (BOX and MRX) for evaluation. Fine-tuning Qwen2.5-7B-Instruct with LoRA and then GRPO, with rewards for temperature accuracy, synoptic correctness and format compliance, raises stylistic alignment with NWS discussions from 0.318 to 0.619 and input grounding from 0.881 to 0.940, while numerical accuracy against the reference discussions stays at about 14\%.

Rather than serializing data directly, agentic systems allow the LLM to retrieve and compute the quantities it needs.
Zephyrus \citep{varambally2026zephyrus} provides a sandboxed Python environment exposing WeatherBench~2 ERA5 data \citep{rasp2024}, a geolocation tool, the Stormer forecasting model \citep{nguyen2024}, and an intermediate-complexity atmospheric simulator, and has an LLM write, execute and iteratively refine code to answer questions ranging from data lookup and forecasting to extreme-event detection, counterfactual reasoning and forecast-discussion writing.
On its accompanying benchmark of over 2,230 questions spanning 49 tasks, the agents substantially outperform text-only LLMs on retrieval and numerical questions, but perform similarly to them on the hardest tasks, and generating textual weather reports remains the weakest capability.
Zephyrus-R1 \citep{yu2026zephyrusr1} builds on the Zephyrus environment and trains VLM agents (Qwen3.5-4B and Qwen3.8-27B) with agentic reinforcement learning to write weather reports. A curriculum first rewards correct answers to verifiable weather-analysis questions and then optimizes a report reward that combines a meteorological rubric with bidirectional claim entailment against operational NWS forecast discussions; the LLM-judge claim labels are audited by three meteorologists. Training improves the mean of six judge-based scores by 26\% and 13\% over the respective base models. Its forecasting tool, however, is an oracle that returns future ERA5 fields rather than the output of a forecasting model, so reports are written from perfect forecasts, whereas Axolotl conditions on real AI weather model rollouts of up to seven days.
Similar pipelines are now deployed at consumer scale: forecast summaries in
Google's Pixel Weather application are generated by a language model \citep{googleweatherbrief2026}.
\subsection{Vision--language models over weather fields}
A second family of approaches renders weather fields as images and processes them with vision--language models (VLMs).
\citet{lawson2025} examined the ability of GPT-4V to interpret meteorological imagery and to support forecast communication.
WeatherQA \citep{ma2024weatherqa} pairs more than 8{,}000 sets of Storm Prediction Center mesoscale-analysis parameters, surface observations and radar reflectivity images with expert-written mesoscale discussions, and evaluates VLMs on multiple-choice identification of the affected area, classification of the urgency and severity of current weather conditions, as well as generating mesoscale discussions, with the strongest model performance falling well short of human forecasters.
ClimateIQA \citep{chen2025climateiqa} frames extreme weather event detection as visual question answering over reanalysis-derived meteorological heatmaps.
CLLMate \citep{li2025cllmate} pairs ERA5 fields with news reports of weather and climate events to pose event forecasting as a multiple-choice task.

Several recent works instead generate general-purpose forecast text from gridded data.
\citet{steele2025promising} fine-tune a VLM to write the UK Shipping Forecast directly from video-encoded gridded forecast fields, and compare it with an LLM given a rules-based textual representation of the same data; the VLM showed promise for visually driven elements such as visibility and sea state but was overall less consistent than the text-based approach.
SynopticBench \citep{higgins2026} pairs forecast images of 500-hPa geopotential height, 2-m temperature anomaly and 850-hPa wind, with filtered AFD text from 117 National Weather Service forecast offices, yielding approximately 1.37 million raw image--text pairs and approximately $457{,}000$ training pairs after restricting to lead times of at most 48 hours and to sentences describing synoptic-scale pressure and temperature features.
LoRA fine-tuning improves open VLMs over their base versions, and the authors propose a location-aware metric for synoptic phenomena (SPACE), showing that conventional text-overlap metrics and LLM judges can rank models that generate synoptic discussions very differently.

Among vision–language approaches, the closest work to ours is WeatherSyn \citep{zheng2026weathersyn}, which fine-tunes Qwen3-VL-8B to generate multi-day structured and constrained area forecast discussions for 31 U.S.\ cities from heatmaps of 12 single-level ERA5 variables \citep{hersbach2020era5} at the initialization time.
Its targets are drawn from the synopsis sections of AFDs over 2017--2022, segmented into daily forecasts and constrained, through aspect-controlled prompting, to eight meteorological aspects.
Training proceeds in three stages: supervised fine-tuning, rejection-sampling fine-tuning to increase lexical diversity, and direct preference optimization.
Corpus construction uses a larger LLM for segmentation and claim extraction, with manual correction of mismatched samples, yielding approximately $6{,}300$ image--report pairs before augmentation.
Evaluation is based on categorical claims (for example, warming, high pressure or a cold front) rather than numerical values.
Because the model receives only the initial atmospheric state, the language model must implicitly perform the forecast itself; the authors report further gains when operational HRES forecast fields are added as inputs, which supports conditioning the language model on the output of a dedicated forecasting model.
\subsection{Learned embeddings from weather models}
Aquilon \citep{varambally2025aquilon} is the most direct precursor to our latent interface.
It encodes a single global ERA5 snapshot ($69$ channels at $1.5^\circ$ resolution) using a pretrained weather model, either a U-Net trained for 6-hour forecasting or the Stormer transformer \citep{nguyen2024}, projects the resulting activations with a two-layer MLP into $1{,}024$ or $2{,}048$ tokens, and fine-tunes LLaMA-3.1-8B with LoRA while also updating the encoder.
Trained on approximately $440{,}000$ templated question--answer pairs covering seven retrieval, forecasting and extreme-event tasks, the embedding-based models gave only modest gains over a fine-tuned text-only LLM, and a training-free program-aided baseline \citep{gao2023pal} performed best on most tasks.
The authors identified more effective weather representations and the inclusion of temporal context as key open directions.

\subsection{Positioning of \project{}}

\project{} differs from this prior work in four main respects.
First, it conditions the LLM on the internal latent state of a frozen AI weather model, rather than on decoded fields, rendered images, serialized forecast values or a reanalysis snapshot, and the latents are taken from rollouts of one to seven days at four valid times, so the LLM receives both forecast information and its temporal evolution.
Second, its targets are free-form, expert-derived text that includes numerical values and near-term trends, rather than templated answers or categorical claims.
Third, an automated pipeline extracts and preprocesses the data, enabling large-scale dataset construction without manual annotation and yielding more than $800{,}000$ paired instances.
This is substantially larger than the WeatherSyn, AFDBench and Aquilon datasets and comparable in scale to SynopticBench, from which it differs in using AI weather model forecast states and near-term rather than synoptic-scale targets.
Fourth, we demonstrate the effectiveness of the latent interface used by \project{}, by comparing it to gridded and textual-statistics interfaces in like-for-like experiments, which allows the effect of the interface itself to be assessed directly.
Prior work focuses on a single interface in isolation.

\section{Experiments}\label{sec:experiments}
We test \project{} on two tasks. The first task is tightly controlled and arguably less directly relevant to real-world forecasting, but evaluation is simple and unambiguous. The second task is more open-ended and directly relevant for applications, but harder to evaluate systematically. The first task is a multiple-choice question (MCQ) task in which the model must select the correct forecast for a specified date, time, and location from four alternatives.
This provides a clear and controlled way to test whether the model can identify and reason about important weather information from each weather-state representation.
We then move to the more difficult and less constrained task of generating concise AFDs that are consistent with the ground-truth ones.
Evaluation of the generation task is more challenging, because forecasts can be correct even if they are worded differently from the reference AFD.
Across both tasks, we evaluate the three weather-state input configurations introduced in~\cref{sec:method}: text-based variable forecast summaries (\emph{Statistics}), gridded weather variables (\emph{Gridded}), and latent representations (\emph{Latents}) that are generated by the AI forecasting model.
Our experiments assess two forms of generalization: generalization to a future year for regions observed during training and generalization to held-out forecast regions.

We use Gemma-4-E4B-it~\citep{deepmind2026gemma4} as the base LLM for all trained configurations and Gemma 0-shot baselines. We follow the same optimization protocol for all fine-tuned configurations.
The base LLM parameters remain frozen; task adaptation is restricted to rank-16 LoRA~\citep{hu2022lora} parameters and, for \emph{Latents} and \emph{Gridded}, the corresponding projector. For Latents and Gridded, these trainable components account for $0.47\%$ of the total LLM parameters.
We also use Gemma-4-31B-it~\citep{deepmind2026gemma4} as the LLM-as-a-judge.
We additionally evaluate Gemini-3.8-Flash~\citep{gemini38flash2026} as a 0-shot frontier-model baseline.
No parameters are trained for this configuration.
We train the MCQ models in two stages, as described in the next section, for four epochs in total, while training the generation models for fifteen epochs. All models are optimized with AdamW~\citep{loshchilov2018decoupled}, with a learning rate schedule with linear warm-up followed by cosine decay and an effective batch size of 32.
We train separate models for each task and input configuration. 
For the rollout-horizon and training-set-size ablations, we fine-tune separate models independently for each rollout horizon or training period.
Full optimization settings and compute hardware are reported in Appendix~\ref{app:optim_details}.
\begin{figure*}[t]
    \centering

    \begin{tcolorbox}[
        enhanced,
        width=0.94\textwidth,
        colback=white,
        colframe=mcqgreen!65!black,
        boxrule=0.8pt,
        arc=1.8mm,
        left=3mm,
        right=3mm,
        top=2.5mm,
        bottom=2.5mm
    ]

    \begin{minipage}[t]{0.98\linewidth}
        \centering
        {\bfseries\large MCQ: Wind Forecast}

        \vspace{1mm}

        {\small
        Gaylord, MI
        \quad $\bullet$ \quad
        27 April 2022, 12:00 local time
        \quad $\bullet$ \quad
        \weatherlabel{windcolor}{\faWind}{Wind}}
    \end{minipage}

    \vspace{2.5mm}

    \begin{tcolorbox}[
        enhanced,
        colback=mcqbluelight,
        colframe=mcqblue!65,
        boxrule=0.5pt,
        arc=1.2mm,
        left=2.5mm,
        right=2.5mm,
        top=1.5mm,
        bottom=1.5mm
    ]

    {\bfseries\color{mcqblue!80!black}Weather Data}

    \vspace{1mm}

    \centering
    \renewcommand{\arraystretch}{1.25}

    \begin{tabularx}{0.97\linewidth}{
        >{\raggedright\arraybackslash}X
        >{\centering\arraybackslash}p{1.6cm}
        >{\centering\arraybackslash}p{2.1cm}
        >{\centering\arraybackslash}p{1.8cm}
        >{\centering\arraybackslash}p{2.0cm}
    }
        \toprule
        \textbf{Local time}
        & \textbf{Temp.}
        & \textbf{Wind}
        & \textbf{Pressure}
        & \textbf{Humidity}
        \\
        \midrule

        Wed 27 Apr, 00:00
        & $28^\circ$F
        & 13 mph NW
        & 1025 hPa
        & 69\%
        \\

        \textbf{Wed 27 Apr, 12:00}
        & \textbf{$\mathbf{34^\circ}$F}
        & \textbf{12 mph N}
        & \textbf{1028 hPa}
        & \textbf{47\%}
        \\

        Thu 28 Apr, 00:00
        & $29^\circ$F
        & 7 mph N
        & 1029 hPa
        & 69\%
        \\

        Thu 28 Apr, 12:00
        & $43^\circ$F
        & 5 mph E
        & 1029 hPa
        & 39\%
        \\

        \bottomrule
    \end{tabularx}

    \end{tcolorbox}

    \vspace{2mm}

    {\small\bfseries
    Which forecast statement best matches the weather data?}

    \vspace{1.5mm}

    \begin{tcolorbox}[
        enhanced,
        colback=mcqgraylight,
        colframe=mcqgray!35,
        boxrule=0.45pt,
        arc=1.2mm,
        left=2mm,
        right=2mm,
        top=1.3mm,
        bottom=1.3mm
    ]
        \optionbadge{mcqgray}{A}
        \hspace{1.5mm}
        \begin{minipage}[t]{0.91\linewidth}
        WSW winds today will diminish tonight, becoming light overnight.
        \end{minipage}
    \end{tcolorbox}

    \vspace{1mm}

    \begin{tcolorbox}[
        enhanced,
        colback=mcqgreenlight,
        colframe=mcqgreen,
        boxrule=0.9pt,
        arc=1.2mm,
        left=2mm,
        right=2mm,
        top=1.3mm,
        bottom=1.3mm
    ]
        \optionbadge{mcqgreen}{B}
        \hspace{1.5mm}
        \begin{minipage}[t]{0.76\linewidth}
        A NW flow is driving lake-effect snow showers.
        Winds will diminish tonight.
        \end{minipage}
        \hfill
        \begin{minipage}[t]{0.13\linewidth}
            \raggedleft
            \tcbox[
                on line,
                colback=mcqgreen,
                colframe=mcqgreen,
                boxrule=0pt,
                arc=1.3mm,
                left=3pt,
                right=3pt,
                top=1.5pt,
                bottom=1.5pt,
                fontupper=\bfseries\scriptsize,
                colupper=white
            ]{Correct}
        \end{minipage}
    \end{tcolorbox}

    \vspace{1mm}

    \begin{tcolorbox}[
        enhanced,
        colback=mcqgraylight,
        colframe=mcqgray!35,
        boxrule=0.45pt,
        arc=1.2mm,
        left=2mm,
        right=2mm,
        top=1.3mm,
        bottom=1.3mm
    ]
        \optionbadge{mcqgray}{C}
        \hspace{1.5mm}
        \begin{minipage}[t]{0.91\linewidth}
        Gusty southwest winds, at times over 40 mph, will slowly
        subside tonight. Gusts up to and over 30 mph will continue
        at times, but will fall below advisory levels quickly this
        evening.
        \end{minipage}
    \end{tcolorbox}

    \vspace{1mm}

    \begin{tcolorbox}[
        enhanced,
        colback=mcqgraylight,
        colframe=mcqgray!35,
        boxrule=0.45pt,
        arc=1.2mm,
        left=2mm,
        right=2mm,
        top=1.3mm,
        bottom=1.3mm
    ]
        \optionbadge{mcqgray}{D}
        \hspace{1.5mm}
        \begin{minipage}[t]{0.91\linewidth}
        Winds are light or calm early this morning. Easterly
        low-level winds will strengthen today, then diminish tonight.
        \end{minipage}
    \end{tcolorbox}

    \vspace{1.5mm}

    \begin{center}
        \small
        \textbf{Model prediction:}
        \optionbadge{mcqgreen}{B}
        \hspace{2mm}
        \textcolor{mcqgreen!70!black}{\bfseries Correct}
    \end{center}

    \end{tcolorbox}

    \caption{
     \textbf{MCQ sample}. An MCQ sample for the \emph{Statistics} configuration. The model receives weather-state information at multiple time points and selects the forecast statement that best agrees with the supplied weather state. The correct answer and model prediction are both option B.
    }
    \label{fig:mcq_instance}
\end{figure*}
\subsection{Multiple-Choice Questions (MCQs)}
The MCQ task provides a controlled first test of how effectively each interface communicates the forecast state to the language model.
Unlike the generation task, each example has a single correct answer, allowing performance to be measured directly through accuracy.
For each AFD and variable $v \in \mathcal{V}$, we construct an MCQ whose correct answer is the corresponding AFD summary, alongside three distractors drawn from summaries of the same variable and region in other AFDs.
The LLM is prompted to select the option that best matches the supplied weather state at time $t$ and region $r \in \mathcal{R}$.
Answer choices are shuffled for each example during training and evaluation to prevent answer-position biases.
To construct meteorologically plausible distractors and minimize the influence of temporal cues, we draw distractors from AFDs issued exactly 7, 14, or 21 days before or after the target AFD, and within 2 hours of its issuance time.
These constraints ensure that distractors describe plausible weather for the same time of year, while matching the day of week and approximately matching the time of day reduces the risk of eliminating distractors based on temporal inconsistencies with the prompt.
The resulting MCQs encourage the model to discriminate between 
meteorologically plausible alternatives based on the given weather state rather than relying on superficial temporal cues.
During training, we follow a two-stage procedure that progressively introduces temporal constraints on distractor selection; this resembles curriculum learning~\citep{bengio2009curriculum}.
In the first stage, distractors are drawn from AFDs issued 7--14 days before or after the target AFD, without restricting their issuance time.
In the second stage, training proceeds with the more constrained distractor selection strategy described above, which is also used exclusively to construct the evaluation examples.
This two-stage training procedure is used consistently across all MCQ experiments, including the rollout-horizon and training-set-size ablations (\cref{fig:mcq_rollout,fig:mcq_training_years}, respectively), 
with both stages restricted to the corresponding rollout horizon or training period.
We report accuracy as the percentage of correctly selected answers.
An example MCQ appears in \cref{fig:mcq_instance}, with system and user prompts in Appendix~\ref{app:mcq_prompts}.


\subsection{Near-Term AFD Generation}
Having established the controlled MCQ setting, we then evaluate whether the same interfaces support open-ended forecast generation.
For each variable $v \in \mathcal{V}$ in each AFD, the LLM is prompted to generate a forecast for the variable $v$.
Example system and user prompts can be found in Appendix~\ref{app:generation_prompts}.
To evaluate how well the generated variable forecasts reflect the ground truth variable summaries, we use two approaches.
The first approach uses a second LLM-as-a-judge~\citep{zheng2023judging}.
This second LLM is prompted to use a prespecified seven-point scale to rate how similar and consistent the generated variable forecast is to the ground truth variable summary. 
We use a seven-point scale because (at least human) raters on Likert-type scales tend to avoid the endpoints and cluster around the middle~\citep{bishop2015Use}, a tendency that has also been observed in LLMs-as-a-judge~\citep{sahoo2025quantitativellmjudges,messing2026hiddenmeasurementerrorllm}. With fewer levels, this tendency can compress judgments into a narrow band, making configurations hard to separate, whereas seven levels retain finer graded distinctions without introducing so many categories that adjacent levels become hard to tell apart.
The system and user prompts for the LLM-as-a-judge are given in Appendix~\ref{app:judge_prompt}.

The second evaluation approach trains a discriminator to determine whether a forecast for a variable $v$ is consistent with a given input weather state.
To construct the training data, we reformulate the MCQ datasets as binary true--false classification tasks.
For each weather state at time $t$ and region $r$, we select the correct variable forecast with probability $50\%$ and assign it the label \textit{True}.
Otherwise, we randomly select one of the three distractor forecasts and assign it the label \textit{False}.
We then train a discriminator model on this true--false dataset, expecting that it will learn to differentiate when the variable forecast is matched to the weather state and when it is not.
We use the same two-stage procedure as in the MCQ task to train the discriminator.
Once the discriminator is trained, we can pass generated variable forecasts along with their corresponding weather states into the discriminator and record the pass rate (i.e.~the percentage of \textit{True} responses) as the evaluation metric.
As a sanity check, we also evaluate the discriminator on ground-truth variable forecasts, which are expected to yield a high, but not necessarily perfect, pass rate. This is because the ground-truth forecasts are derived from AFDs written close to the forecast valid time and may not fully agree with the AI weather model's predicted state.
As a further verification that this model is producing meaningful predictions, we pass in a \emph{mismatched} test set that has an incorrect weather state that does not correspond with the ground truth or generated variable forecasts. 
When evaluated, the mismatched dataset should have a low pass rate.
\subsection{Additional Configurations}
In addition to the \emph{Statistics}, \emph{Gridded}, and \emph{Latents} weather states, we include two control baselines: \emph{0-shot} and \emph{No-Weather}.
The \emph{0-shot} baseline allows us to measure the contribution of fine-tuning the LLM versus using the pretrained weights.
The \emph{No-Weather} control removes the weather state information from the prompt while retaining the target forecast region, latitude, longitude, and local timestamp.
The purpose of this baseline is to measure the contribution of the weather data to the predictions that the LLM makes.
This is important for two reasons: (i) Since the evaluation examples may predate the model's pretraining cutoff, strong performance without a supplied weather state could reflect memorized historical forecasts, climatological knowledge, or linguistic cues rather than reasoning over the forecast at hand. (ii)~\cite{gu2026evaluating} find that frontier LLMs can guess the correct answer even with key inputs removed using shortcuts. We want to establish whether this is happening in our task.
For these additional configurations, we use two models for \emph{0-shot} evaluation: a small open-weight LLM, Gemma-4-E4B-it, and the more capable Gemini-3.8-Flash frontier model, with internet access and tool use disabled.
Owing to the frontier model's inference cost, we restrict Gemini-3.8-Flash evaluation to the time split.
In the results, the suffix \emph{-ft} denotes a fine-tuned model, whereas \emph{-0} denotes a pretrained model evaluated without task-specific fine-tuning.
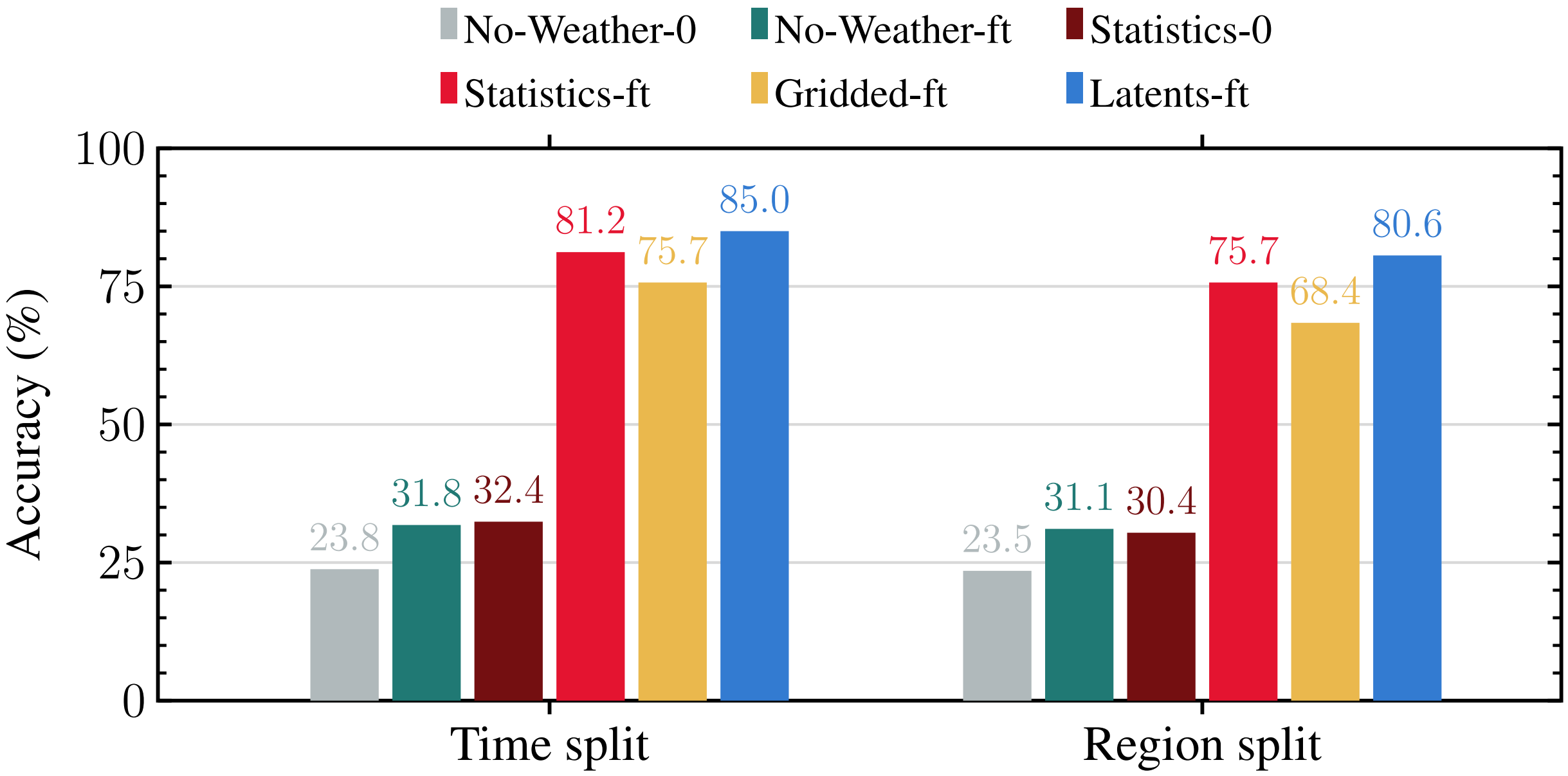
\begin{figure*}[t]
    \centering
    \begin{tikzpicture}
        \begin{axis}[
            width=0.97\textwidth,
            height=0.44\textwidth,
            ymin=0,
            ymax=100,
            xmin=0.40,
            xmax=2.55,
            ylabel={Accuracy (\%)},
            ylabel style={font=\Large},
            xtick={1.,2.},
            xticklabels={Time split, Region split},
            xticklabel style={font=\Large},
            ytick={0,25,50,75,100},
            yticklabel style={font=\Large},
            minor y tick num=4,
            ymajorgrids=true,
            xmajorgrids=false,
            grid style={draw=gray!30,line width=0.8pt},
            axis line style={black,line width=1.1pt},
            tick align=inside,
            major tick style={
                black,
                line width=1.1pt,
                major tick length=4pt
            },
            minor tick style={
                black,
                line width=0.9pt,
                minor tick length=2.5pt
            },
            ybar,
            bar width=20pt,
            point meta=y,
            every node near coord/.append style={
                /pgf/number format/fixed,
                /pgf/number format/fixed zerofill,
                /pgf/number format/precision=1
            },
            legend cell align={left},
            legend style={
                at={(0.5,1.04)},
                anchor=south,
                draw=none,
                fill=none,
                font=\large,
                legend columns=3,
                /tikz/every even column/.append style={
                    column sep=14pt
                },
                row sep=5pt
            },
            clip=false
        ]

        \addplot+[
            fill=noweather_zeroshotcolor,
            draw=none,
            nodes near coords,
            nodes near coords style={
                text=noweather_zeroshotcolor,
                font=\large,
                yshift=2pt
            },
            legend image code/.code={
                \draw[fill=noweather_zeroshotcolor,draw=none]
                    (0cm,-0.08cm) rectangle (0.17cm,0.24cm);
            },
            bar shift=-60pt,
            error bars/y dir=both,
            error bars/y explicit,
            error bars/error bar style={
                line width=1.5pt,
                draw=black!80
            },
            error bars/error mark options={
                rotate=90,
                mark size=3.5pt,
                line width=1.5pt,
                draw=black!80
            }
        ]
        coordinates {
            (1,23.8) 
            (2,23.5) 
        };
        \addlegendentry{No-Weather-0}

        \addplot+[
            fill=noweathercolor,
            draw=none,
            nodes near coords,
            nodes near coords style={
                text=noweathercolor,
                font=\large,
                yshift=2pt
            },
            legend image code/.code={
                \draw[fill=noweathercolor,draw=none]
                    (0cm,-0.08cm) rectangle (0.17cm,0.24cm);
            },
            bar shift=-36pt,
            error bars/y dir=both,
            error bars/y explicit,
            error bars/error bar style={
                line width=1.5pt,
                draw=black!80
            },
            error bars/error mark options={
                rotate=90,
                mark size=3.5pt,
                line width=1.5pt,
                draw=black!80
            }
        ]
        coordinates {
            (1,31.8) 
            (2,31.1) 
        };
        \addlegendentry{No-Weather-ft}

        \addplot+[
            fill=stats_zeroshotcolor,
            draw=none,
            nodes near coords,
            nodes near coords style={
                text=stats_zeroshotcolor,
                font=\large,
                yshift=2pt
            },
            legend image code/.code={
                \draw[fill=stats_zeroshotcolor,draw=none]
                    (0cm,-0.08cm) rectangle (0.17cm,0.24cm);
            },
            bar shift=-12pt,
            error bars/y dir=both,
            error bars/y explicit,
            error bars/error bar style={
                line width=1.5pt,
                draw=black!80
            },
            error bars/error mark options={
                rotate=90,
                mark size=3.5pt,
                line width=1.5pt,
                draw=black!80
            }
        ]
        coordinates {
            (1,32.4) 
            (2,30.4) 
        };
        \addlegendentry{Statistics-0}

        \addplot+[
            fill=statscolor,
            draw=none,
            nodes near coords,
            nodes near coords style={
                text=statscolor,
                font=\large,
                yshift=2pt
            },
            legend image code/.code={
                \draw[fill=statscolor,draw=none]
                    (0cm,-0.08cm) rectangle (0.17cm,0.24cm);
            },
            bar shift=12pt,
            error bars/y dir=both,
            error bars/y explicit,
            error bars/error bar style={
                line width=1.5pt,
                draw=black!80
            },
            error bars/error mark options={
                rotate=90,
                mark size=3.5pt,
                line width=1.5pt,
                draw=black!80
            }
        ]
        coordinates {
            (1,81.2) 
            (2,75.7) 
        };
        \addlegendentry{Statistics-ft}

        \addplot+[
            fill=gridcolor,
            draw=none,
            nodes near coords,
            nodes near coords style={
                text=gridcolor,
                font=\large,
                yshift=2pt
            },
            legend image code/.code={
                \draw[fill=gridcolor,draw=none]
                    (0cm,-0.08cm) rectangle (0.17cm,0.24cm);
            },
            bar shift=36pt,
            error bars/y dir=both,
            error bars/y explicit,
            error bars/error bar style={
                line width=1.5pt,
                draw=black!80
            },
            error bars/error mark options={
                rotate=90,
                mark size=3.5pt,
                line width=1.5pt,
                draw=black!80
            }
        ]
        coordinates {
            (1,75.7) 
            (2,68.4) 
        };
        \addlegendentry{Gridded-ft}

        \addplot+[
            fill=latentcolor,
            draw=none,
            nodes near coords,
            nodes near coords style={
                text=latentcolor,
                font=\large,
                yshift=2pt
            },
            legend image code/.code={
                \draw[fill=latentcolor,draw=none]
                    (0cm,-0.08cm) rectangle (0.17cm,0.24cm);
            },
            bar shift=60pt,
            error bars/y dir=both,
            error bars/y explicit,
            error bars/error bar style={
                line width=1.5pt,
                draw=black!80
            },
            error bars/error mark options={
                rotate=90,
                mark size=3.5pt,
                line width=1.5pt,
                draw=black!80
            }
        ]
        coordinates {
            (1,85.0) 
            (2,80.6) 
        };
        \addlegendentry{Latents-ft}

        \end{axis}
    \end{tikzpicture}

    \caption{\textbf{MCQ Performance Across Input Configurations.}
    Accuracy (\%) on the MCQ task using 1-day rollout data. All configurations utilize either a fine-tuned (``-ft'' suffix) or a pretrained (``-0'' suffix) base LLM.}
    \label{fig:mcq_results_bars}
\end{figure*}
\subsection{MCQ Results}
\label{sec:mcq_results}
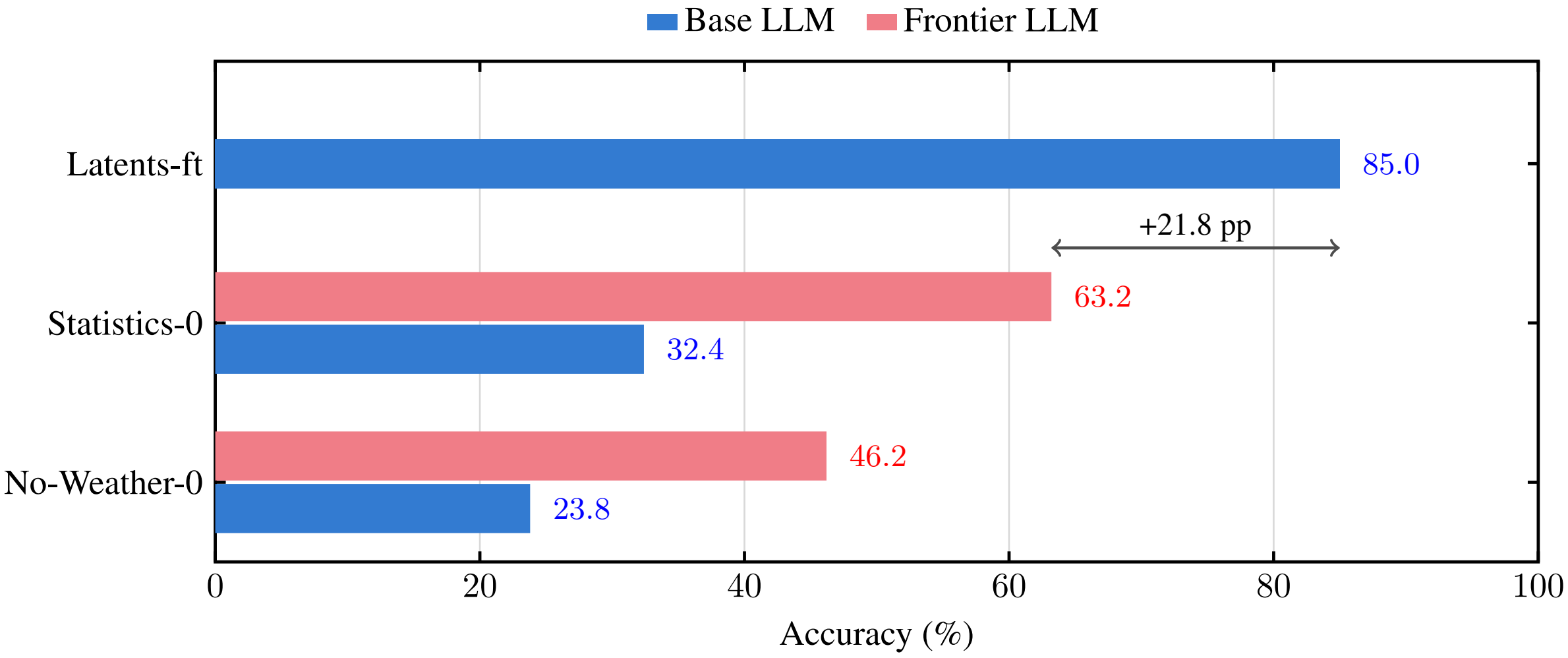
\begin{figure}[t]
    \centering
    \begin{tikzpicture}
        \begin{axis}[
            width=0.9\columnwidth,
            height=0.4\columnwidth,
            xbar,
            xmin=0,
            xmax=100,
            ymin=0.55,
            ymax=2.75,
            xlabel={Accuracy (\%)},
            xlabel style={font=\normalsize},
            xtick={0,20,40,60,80,100},
            xticklabel style={font=\normalsize},
            ytick={0.9,1.6,2.3},
            yticklabels={
                No-Weather-0,
                Statistics-0,
                Latents-ft
            },
            yticklabel style={font=\normalsize},
            xmajorgrids=true,
            ymajorgrids=false,
            grid style={
                draw=gray!30,
                line width=0.5pt
            },
            axis line style={
                black,
                line width=0.9pt
            },
            tick align=inside,
            major tick style={
                black,
                line width=0.9pt,
                major tick length=3pt
            },
            bar width=14pt,
            legend style={
                at={(0.5,1.02)},
                anchor=south,
                draw=none,
                fill=none,
                font=\normalsize,
                legend columns=2,
                /tikz/every even column/.append style={
                    column sep=7pt
                }
            },
            nodes near coords,
            every node near coord/.append style={
                font=\small,
                xshift=3pt,
                anchor=west,
                /pgf/number format/fixed,
                /pgf/number format/fixed zerofill,
                /pgf/number format/precision=1
            },
            point meta=x,
            clip=false
        ]

        \addplot+[
            fill=latentcolor,
            draw=none,
            bar shift=-7.5pt,
            error bars/x dir=both,
            error bars/x explicit,
            error bars/error bar style={
                line width=1.0pt,
                draw=black!80
            },
            error bars/error mark options={
                rotate=90,
                mark size=2.2pt,
                line width=1.0pt,
                draw=black!80
            },
            legend image code/.code={
                \draw[fill=latentcolor,draw=none]
                    (0cm,-0.08cm) rectangle (0.30cm,0.08cm);
            }
        ]
        coordinates {
            (23.8,0.9) 
            (32.4,1.6) 
        };
        \addlegendentry{Base LLM}

        \addplot+[
            fill=geministatscolor,
            draw=none,
            bar shift=7.5pt,
            legend image code/.code={
                \draw[fill=geministatscolor,draw=none]
                    (0cm,-0.08cm) rectangle (0.30cm,0.08cm);
            }
        ]
        coordinates {
            (46.2,0.9)
            (63.2,1.6)
        };
        \addlegendentry{Frontier LLM}

        \addplot+[
            fill=latentcolor,
            draw=none,
            nodes near coords,
            nodes near coords style={text=blue},
            bar shift=0pt,
            error bars/x dir=both,
            error bars/x explicit,
            error bars/error bar style={
                line width=1.1pt,
                draw=black!85
            },
            error bars/error mark options={
                rotate=90,
                mark size=2.4pt,
                line width=1.1pt,
                draw=black!85
            },
        ]
        coordinates {
            (85.0,2.3) 
        };

        \draw[
            <->,
            black!70,
            line width=0.9pt
        ]
        (axis cs:63.2,1.93)
        --
        (axis cs:85.0,1.93);

        \node[
            font=\small,
            fill=white,
            inner sep=1pt
        ]
        at (axis cs:74.1,2.02)
        {+21.8 pp};

        \end{axis}
    \end{tikzpicture}

    \caption{\textbf{Base and Frontier LLM Comparison.} MCQ accuracy comparison of zero-shot base and frontier LLMs with the fine-tuned base LLM system using latents (1-day rollouts). All results are based on the time-split test set.}
    \label{fig:gemini_gemma_latents_comparison}
\end{figure}

\begin{figure}[t]
    \centering
    \includegraphics[width=\linewidth]{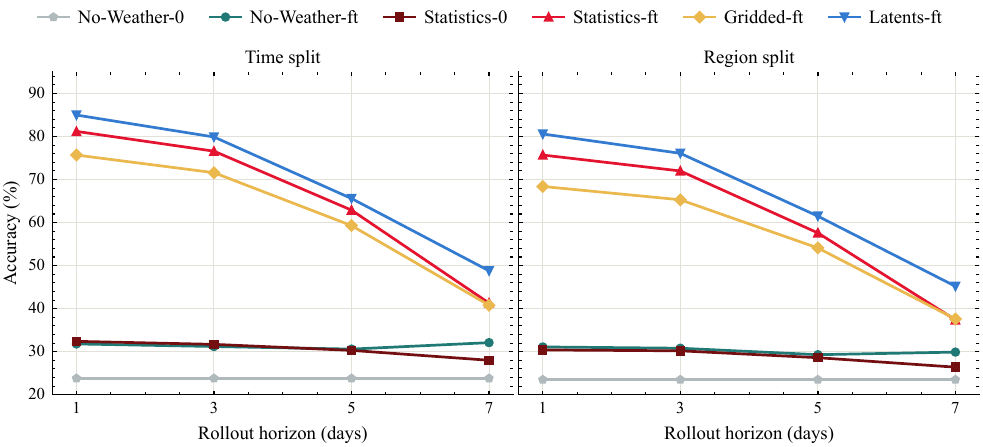}
    \caption{\textbf{MCQ Performance Across Rollout Horizons.} Accuracy (\%) on the MCQ task as a function of forecast rollout horizon, for the time split (left) and region split (right). A separate model is trained for each input configuration and rollout horizon using the two-stage MCQ training procedure, with both stages restricted to data from the corresponding horizon.}
    \label{fig:mcq_rollout}
\end{figure}

\begin{figure*}
    \centering
    \begin{tikzpicture}
        \begin{axis}[
            width=0.97\textwidth,
            height=0.4\textwidth,
            ymin=57,
            ymax=87,
            xmin=0.85,
            xmax=5.15,
            ylabel={Accuracy (\%)},
            xlabel={Training period (number of years)},
            ylabel style={font=\normalsize},
            xlabel style={font=\normalsize, yshift=-3pt},
            xtick={1,2,3,4,5},
            xticklabels={
                {2020\\(1 yr)},
                {2019--2020\\(2 yrs)},
                {2017--2020\\(4 yrs)},
                {2013--2020\\(8 yrs)},
                {2007--2020\\(14 yrs)}
            },
            xticklabel style={
                font=\normalsize,
                align=center
            },
            ytick={60,65,70,75,80,85},
            yticklabel style={font=\normalsize},
            ymajorgrids=true,
            xmajorgrids=false,
            grid style={
                draw=gray!30,
                line width=0.7pt
            },
            axis line style={
                black!65,
                line width=0.8pt
            },
            axis x line*=bottom,
            axis y line*=left,
            tick style={draw=none},
            legend style={
                at={(0.01,0.98)},
                anchor=north west,
                draw=gray!35,
                fill=white,
                fill opacity=0.95,
                text opacity=1,
                rounded corners=2pt,
                font=\normalsize,
                row sep=2pt,
                inner xsep=6pt,
                inner ysep=4pt
            },
            legend cell align={left},
            clip=false
        ]

        \addplot[
            color=blue!75!black,
            line width=2pt,
            mark=*,
            mark size=3.5pt,
            mark options={
                fill=blue!75!black,
                draw=blue!75!black
            }
        ]
        coordinates {
            (1,66.4)
            (2,72.5)
            (3,76.1)
            (4,79.8)
            (5,85.0)
        };
        \addlegendentry{Time split}

        \node[
            text=blue!75!black,
            font=\small,
            anchor=south,
            yshift=5pt
        ] at (axis cs:1,66.4) {66.4};

        \node[
            text=blue!75!black,
            font=\small,
            anchor=south,
            yshift=5pt
        ] at (axis cs:2,72.5) {72.5};

        \node[
            text=blue!75!black,
            font=\small,
            anchor=south,
            yshift=5pt
        ] at (axis cs:3,76.1) {76.1};

        \node[
            text=blue!75!black,
            font=\small,
            anchor=south,
            yshift=5pt
        ] at (axis cs:4,79.8) {79.8};

        \node[
            text=blue!75!black,
            font=\small,
            anchor=south,
            yshift=5pt
        ] at (axis cs:5,85.0) {85.0};

        \addplot[
            color=orange!85!black,
            line width=2pt,
            mark=*,
            mark size=3.5pt,
            mark options={
                fill=orange!85!black,
                draw=orange!85!black
            }
        ]
        coordinates {
            (1,63.2)
            (2,67.2)
            (3,70.9)
            (4,75.1)
            (5,80.6)
        };
        \addlegendentry{Region split}

        \node[
            text=orange!85!black,
            font=\small,
            anchor=north,
            yshift=-5pt
        ] at (axis cs:1,63.2) {63.2};

        \node[
            text=orange!85!black,
            font=\small,
            anchor=north,
            yshift=-5pt
        ] at (axis cs:2,67.2) {67.2};

        \node[
            text=orange!85!black,
            font=\small,
            anchor=north,
            yshift=-5pt
        ] at (axis cs:3,70.9) {70.9};

        \node[
            text=orange!85!black,
            font=\small,
            anchor=north,
            yshift=-5pt
        ] at (axis cs:4,75.1) {75.1};

        \node[
            text=orange!85!black,
            font=\small,
            anchor=north,
            yshift=-5pt
        ] at (axis cs:5,80.6) {80.6};

        \end{axis}
    \end{tikzpicture}

    \caption{\textbf{MCQ Performance Across Training-Set Sizes.} MCQ accuracy as the amount of training data (1-day rollouts) increases for the time and region splits based on the \emph{Latents-ft} configuration. A separate model is trained for each training period using the two-stage MCQ training procedure, with both stages restricted to data from the corresponding period.}
    \label{fig:mcq_training_years}
\end{figure*}
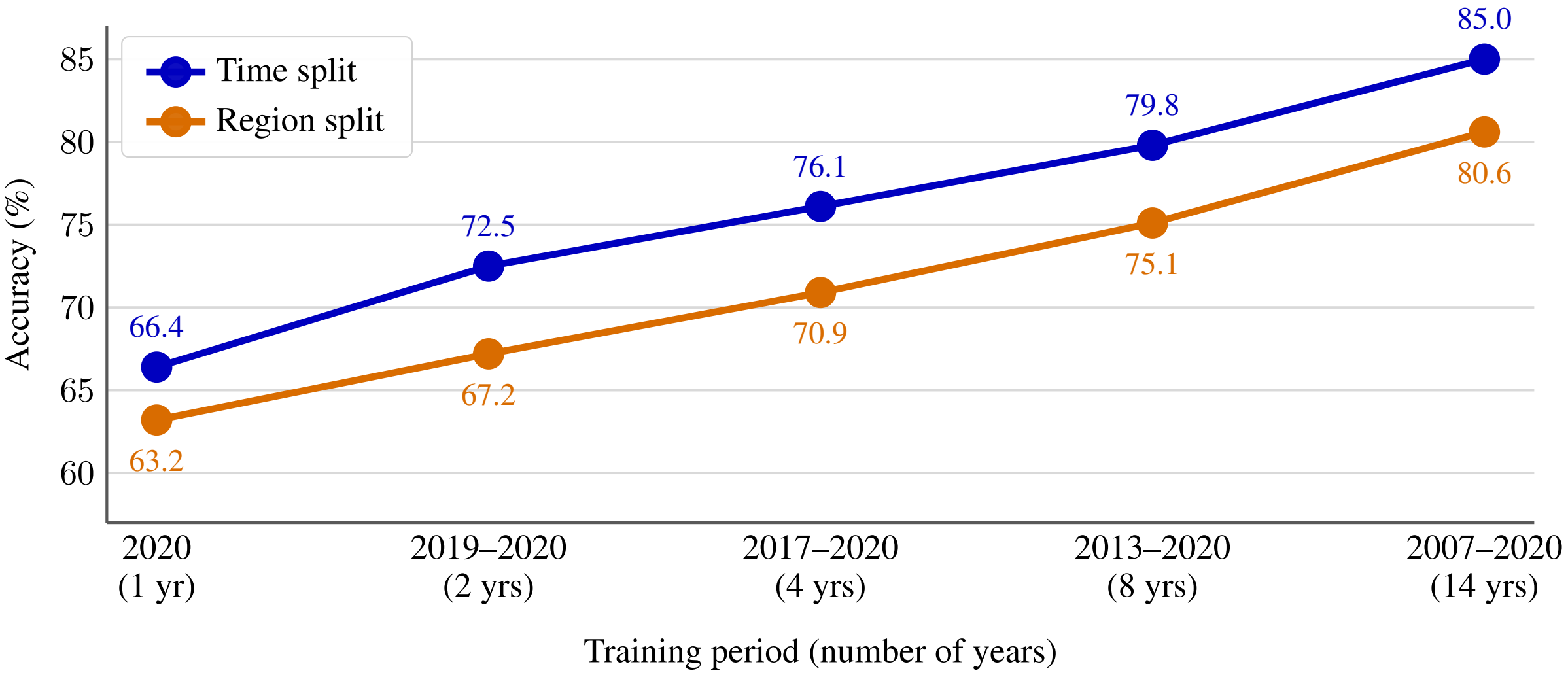

The results of the MCQ experiments are visualized in
\cref{fig:mcq_results_bars,fig:gemini_gemma_latents_comparison,fig:mcq_rollout,fig:mcq_training_years}. Tabular versions of  \cref{fig:mcq_results_bars,fig:gemini_gemma_latents_comparison,fig:mcq_rollout} can be found in \cref{tbl:mcq_results,tbl:mcq_rollout}.
We draw five conclusions from these results:

\paragraph{Weather-state conditioning substantially improves performance.}
\cref{fig:mcq_results_bars} shows that all fine-tuned weather-conditioned configurations substantially outperform \emph{No-Weather-ft}.
Specifically, \emph{Latents-ft} improves accuracy by $53.2$ percentage points on the time split and $49.5$ percentage points on held-out regions over \emph{No-Weather-ft}, demonstrating that the given forecast state provides substantial information beyond location, seasonality, and dataset regularities.
Fine-tuning also substantially improves performance compared to the corresponding 0-shot configurations.

\paragraph{Latents are best overall.}
\cref{fig:mcq_results_bars} shows that \emph{Latents-ft} ranks first on both splits, exceeding \emph{Statistics-ft} by 3.8 percentage points on the time split and 4.9 percentage points on held-out regions; \cref{fig:gemini_gemma_latents_comparison} adds the frontier model on the time split, where \emph{Latents-ft} also outperforms.
In addition, \emph{Statistics-ft} outperforms \emph{Gridded-ft} on both splits, showing that compact summaries remain a strong interface despite discarding spatial information.

\paragraph{Fine-tuning the small base LLM outperforms the frontier LLM.}
\cref{fig:gemini_gemma_latents_comparison} shows that the frontier LLM substantially outperforms the pretrained small base LLM in both the \emph{Statistics-0} and \emph{No-Weather-0} configurations.
However, the base LLM fine-tuned on the latent outputs of the AI weather model outperforms the frontier LLM supplied with \emph{Statistics} by $21.8$ percentage points, highlighting the value of task-specific fine-tuning and effective weather-state conditioning.
In the \emph{No-Weather-0} case, the base LLM achieves $23.8\%$ accuracy, close to the $25\%$ chance level, whereas the frontier LLM achieves $46.2\%$.
This suggests that the frontier LLM can exploit information from the location, date, candidate answers, or pretraining even without an explicit weather state. This likely reflects overlap between the frontier LLM's training set and our test set, so we would expect a large drop in accuracy if the frontier LLM were used in a real-time system.
Providing \emph{Statistics} increases the frontier LLM's accuracy by a further $17$ percentage points to $63.2\%$, demonstrating that the given weather information provides additional signal. Again, we would expect performance to drop significantly from this value in a real-time deployment.

\paragraph{Performance degrades as the rollout horizon increases.}
For each input configuration and rollout horizon, we fine-tune a separate model using only data from that horizon.
\cref{fig:mcq_rollout} shows that \emph{Latents-ft} achieves the highest accuracy at every horizon from 1 to 7 days on both splits.
However, its time-split accuracy decreases substantially from $85.0\%$ at one day to $48.8\%$ at seven days.
The other weather-conditioned configurations exhibit similar declines, consistent with the increasing uncertainty of weather forecasts at longer rollout horizons.
The No-Weather configurations remain approximately constant across horizons, as they do not receive weather-state information, while \emph{Statistics-0} exhibits some variation, but stays near chance throughout.

\paragraph{Performance improves with longer training periods.}
For each training period in \cref{fig:mcq_training_years}, we fine-tune a separate \emph{Latents-ft} model.
Expanding the training period from 2020 alone to 2007--2020 improves accuracy by $18.6$ percentage points on the time split and $17.4$ percentage points on the region split.
These improvements across both splits suggest that data scaling could improve both time generalization and geographic transfer.

\subsection{Generation results}
\begin{figure*}[t]
\centering

\begin{tcolorbox}[
    enhanced,
    colback=green!2,
    colframe=green!40!black,
    boxrule=0.5pt,
    arc=2pt,
    left=5pt,
    right=5pt,
    top=5pt,
    bottom=5pt
]
\small

\begin{minipage}[t]{0.98\linewidth}
    \centering
    {\bfseries\large Generation Sample}

    \vspace{1mm}

    {\small
    Newport, NC
    \quad $\bullet$ \quad
    29 November 2022, 14:43
    }
\end{minipage}

\vspace{3mm}

\begin{tabularx}{\textwidth}{
    >{\raggedright\arraybackslash}p{0.15\textwidth}
    >{\raggedright\arraybackslash}X
    >{\raggedright\arraybackslash}X
}

&
\textbf{Generated}
&
\textbf{Ground Truth}
\\[3pt]

\hline
\\[-5pt]

\raisebox{-0.65cm}{\weatherlabel{tempcolor}{\faThermometerHalf}{Temperature}}
&
Lows are expected to be in the upper 40s to mid 50s early, with temperatures becoming steady or rising later due to increasing warm air advection.
&
Lows falling into the upper 40s to mid 50s this evening, then gradually rising overnight and early Wednesday morning due to strong warm air advection (WAA). A non-diurnal temperature curve is expected.
\\[1.5cm]

\raisebox{-0.55cm}{\weatherlabel{pressurecolor}{\faTachometer*}{Pressure}}
&
High pressure will slide off the coast.
&
A 1026mb high pressure system is centered over the NE and Mid-Atlantic, extending down the eastern seaboard, and will slide off the east coast tonight. Weak coastal troughing will develop.
\\[1.5cm]

\raisebox{-0.25cm}{\weatherlabel{humiditycolor}{\faTint}{Humidity}}
&
Moisture will increase overnight.
&
Strong moisture advection is expected overnight.
\\[1.0cm]

\raisebox{-0.25cm}{\weatherlabel{windcolor}{\faWind}{Wind}}
&
Winds will be light early, then increase from the southeast to south overnight.
&
Low-level flow will become southeasterly, strengthening to southerly overnight.
\\

\end{tabularx}

\end{tcolorbox}

\caption{\textbf{Generation sample.} Generated forecasts and ground-truth summaries for each variable for Newport, NC, rated 7 on all four variables. The generated AFDs are from the \textit{Latents-ft} configuration.}
\label{fig:gen_instance}

\end{figure*}
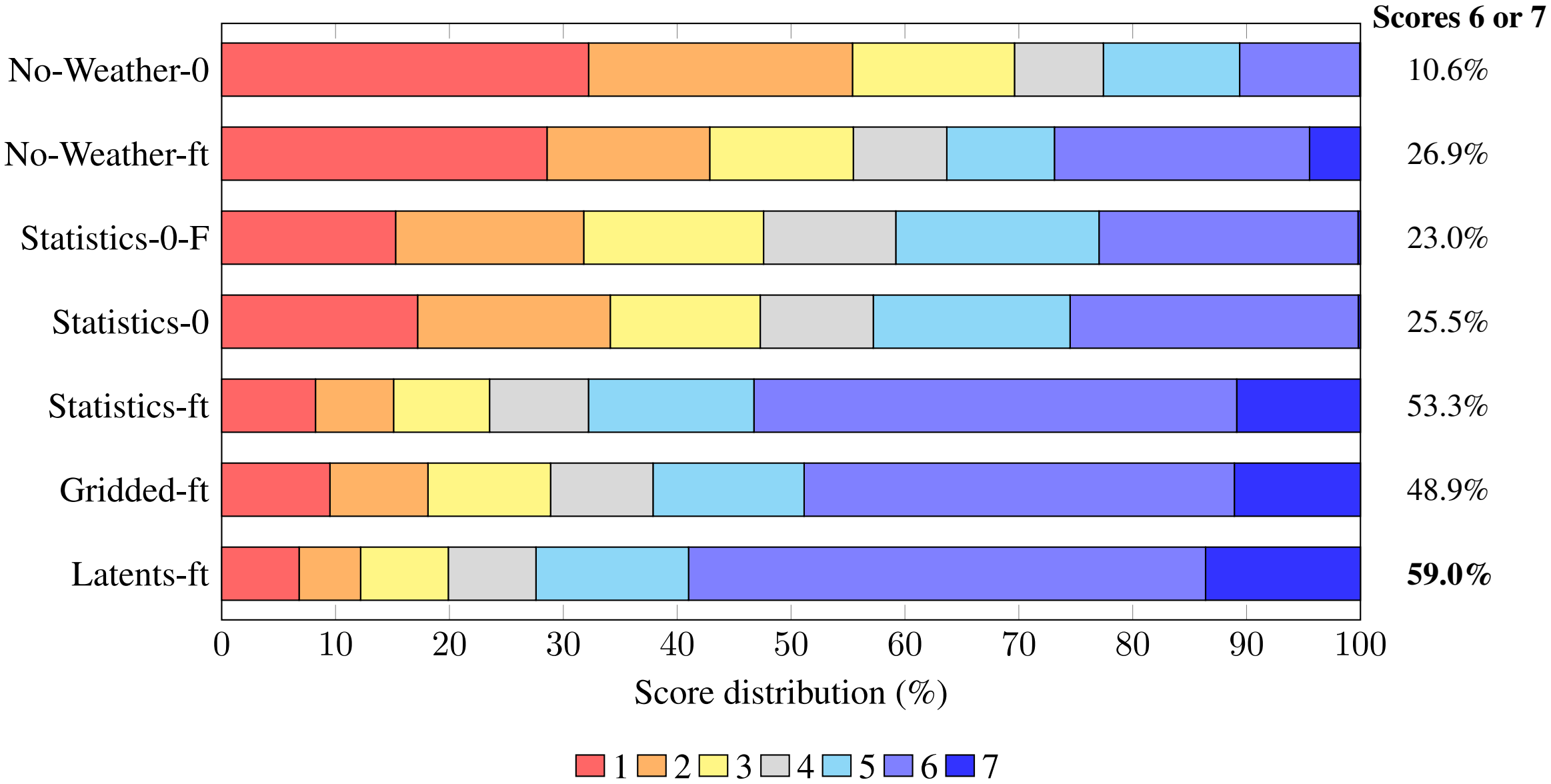
\begin{figure*}[t]
    \centering
    \begin{tikzpicture}
        \begin{axis}[
            xbar stacked,
            xmin=0,
            xmax=100,
            ymin=-0.55,
            ymax=6.55,
            ytick={0,1,2,3,4,5,6},
            yticklabels={
                Latents-ft,
                Gridded-ft,
                Statistics-ft,
                Statistics-0,
                Statistics-0-F,
                No-Weather-ft,
                No-Weather-0
            },
            xlabel={Score distribution (\%)},
            xtick={0,10,20,30,40,50,60,70,80,90,100},
            width=0.78\linewidth,
            height=7.5cm,
            bar width=15pt,
            clip=false,
            legend style={
                at={(0.5,-0.20)},
                anchor=north,
                legend columns=7,
                draw=none
            },
            cycle list={
                {fill=red!60},
                {fill=orange!60},
                {fill=yellow!60},
                {fill=gray!30},
                {fill=cyan!40},
                {fill=blue!50},
                {fill=blue!80}
            }
        ]
        
        \addplot coordinates {
            (6.8,0)
            (9.506064,1)
            (8.237379,2)
            (17.206102,3)
            (15.273280,4)
            (28.568438,5)
            (32.222408,6)
        };

        \addplot coordinates {
            (5.4,0)
            (8.608634,1)
            (6.858435,2)
            (16.917194,3)
            (16.519652,4)
            (14.289104,5)
            (23.170323,6)
        };

        \addplot coordinates {
            (7.7,0)
            (10.767771,1)
            (8.425798,2)
            (13.168362,3)
            (15.791090,4)
            (12.610085,5)
            (14.227098,6)
        };

        \addplot coordinates {
            (7.7,0)
            (8.995241,1)
            (8.688188,2)
            (9.930355,3)
            (11.613723,4)
            (8.209466,5)
            (7.805784,6)
        };

        \addplot coordinates {
            (13.4,0)
            (13.268852,1)
            (14.530559,2)
            (17.280074,3)
            (17.845578,4)
            (9.448841,5)
            (11.964774,6)
        };

        \addplot coordinates {
            (45.4,0)
            (37.780011,1)
            (42.395567,2)
            (25.308099,3)
            (22.744529,4)
            (22.405058,5)
            (10.546810,6)
        };

        \addplot coordinates {
            (13.6,0)
            (11.073427,1)
            (10.864073,2)
            (0.189814,3)
            (0.212148,4)
            (4.469009,5)
            (0.062804,6)
        };


        \node[
            anchor=south west,
            font=\small\bfseries
        ] at (axis cs:100,6.35)
        {Scores 6 or 7};

        \node[anchor=west, font=\small\bfseries] at (axis cs:103,0) {59.0\%};
        \node[anchor=west, font=\small]          at (axis cs:103,1) {48.9\%};
        \node[anchor=west, font=\small]          at (axis cs:103,2) {53.3\%};
        \node[anchor=west, font=\small]          at (axis cs:103,3) {25.5\%};
        \node[anchor=west, font=\small]          at (axis cs:103,4) {23.0\%};
        \node[anchor=west, font=\small]          at (axis cs:103,5) {26.9\%};
        \node[anchor=west, font=\small]          at (axis cs:103,6) {10.6\%};


        \legend{1, 2, 3, 4, 5, 6, 7}
        \end{axis}
    \end{tikzpicture}
    \caption{\textbf{Generation Score Distributions on the Time Split.} Distribution of LLM-as-a-judge scores across the seven generation configurations on the \textit{time}-split test set using \textit{1-day} rollouts. Values on the right report the percentage of generations receiving high scores (6 or 7). All configurations use either a fine-tuned or pretrained (-0 suffix) base LLM, except Statistics-0-F, which uses a frontier model zero-shot.}
    \label{fig:score_distribution_1d}
\end{figure*}

\cref{fig:score_distribution_1d} shows the distributions of the LLM-as-a-judge scores for the generated variable forecasts for the time split. A similar figure for the region split can be found in~\cref{fig:score_distribution_1d_region} of the appendix.
We see that the \emph{Latents-ft} configuration produces the strongest overall score distribution, with $59.0\%$ of the test set receiving a score of 6 or 7 on the seven-point scale.
On the region split, we see analogous results, although all configurations except \emph{Statistics-0} register a lower percentage of 6 or 7 scores.
Sample variable generations and corresponding ground truth are given in~\cref{fig:gen_instance}.
The figure indicates that the \emph{Latents-ft} configuration is able to generate responses that are highly consistent with the ground truth.
Similar to the MCQ findings, the fine-tuned base LLM substantially outperforms the frontier LLM on the generation task.
We see that the forecast-generation quality depends not only on the linguistic and reasoning capabilities of the LLM, but also on how effectively the weather state is communicated to it.
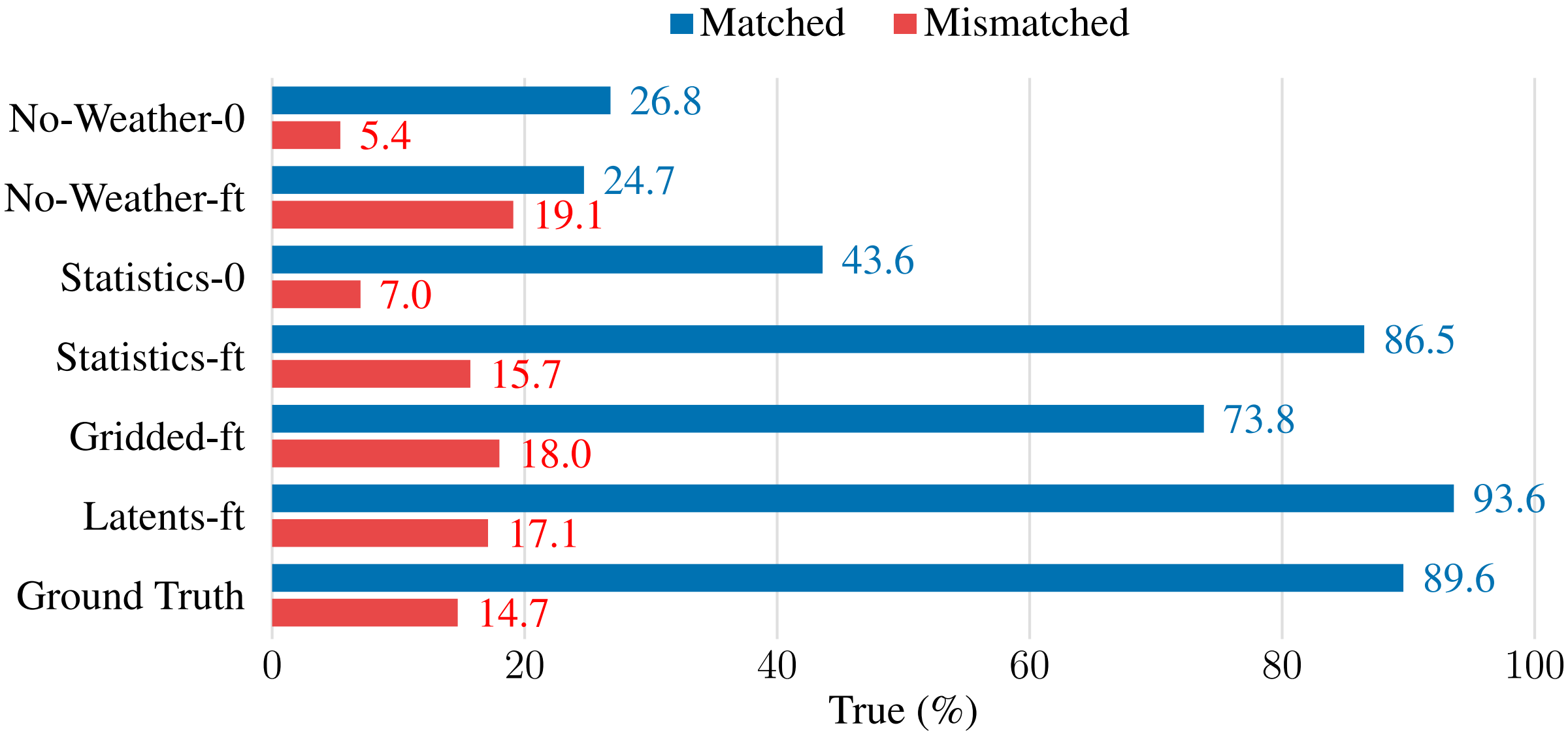
\begin{figure*}
    \centering
    \begin{tikzpicture}
        \begin{axis}[
            width=0.87\textwidth,
            height=0.44\textwidth,
            xbar,
            xmin=0,
            xmax=100,
            ymin=0.45,
            ymax=7.5,
            ytick={1,2,3,4,5,6,7},
            yticklabels={
                Ground Truth,
                Latents-ft,
                Gridded-ft,
                Statistics-ft,
                Statistics-0,
                No-Weather-ft,
                No-Weather-0
            },
            xlabel={True (\%)},
            xlabel style={
                font=\large,
                yshift=2pt
            },
            xtick={0,20,40,60,80,100},
            xticklabel style={
                font=\large
            },
            yticklabel style={
                font=\large
            },
            tick style={draw=none},
            xmajorgrids=true,
            ymajorgrids=false,
            grid style={
                draw=gray!25,
                line width=0.8pt
            },
            axis line style={draw=none},
            axis x line*=bottom,
            axis y line*=left,
            bar width=8pt,
            clip=false,
            legend style={
                at={(0.5,1.04)},
                anchor=south,
                legend columns=2,
                draw=none,
                font=\large,
                /tikz/every even column/.append style={
                    column sep=12pt
                }
            },
            legend image code/.code={
                \draw[#1,draw=none]
                    (0cm,-0.10cm)
                    rectangle
                    (0.23cm,0.10cm);
            },
        ]

        \addplot+[
            xbar,
            fill=matchedblue,
            draw=none,
            bar shift=5pt,
            nodes near coords,
            nodes near coords style={text=matchedblue},
            point meta=explicit symbolic,
            every node near coord/.append style={
                anchor=west,
                font=\large,
                xshift=2pt
            }
        ]
        coordinates {
            (89.6,1) [89.6]
            (93.6,2) [93.6]
            (73.8,3) [73.8]
            (86.5,4) [86.5]
            (43.6,5) [43.6]
            (24.7,6) [24.7]
            (26.8,7) [26.8]
        };
        \addlegendentry{Matched}

        \addplot+[
            xbar,
            fill=mismatchedred,
            draw=none,
            bar shift=-5pt,
            nodes near coords,
            point meta=explicit symbolic,
            every node near coord/.append style={
                anchor=west,
                font=\large,
                xshift=2pt
            }
        ]
        coordinates {
            (14.7,1) [14.7]
            (17.1,2) [17.1]
            (18.0,3) [18.0]
            (15.7,4) [15.7]
            (7.0,5) [7.0]
            (19.1,6) [19.1]
            (5.4,7)  [5.4]
        };
        \addlegendentry{Mismatched}

        \end{axis}
    \end{tikzpicture}

    \caption{\textbf{Weather-State--Text Consistency Evaluation.} The blue Matched bars show the percentage of forecasts classified as consistent with their corresponding weather state. The red Mismatched bars show the same percentage after pairing forecasts with incorrect weather states; their lower values provide a sanity check. The results are based on the time-split test set and 1-day rollouts.}
    \label{fig:true_false_results}
\end{figure*}

\cref{fig:true_false_results} reinforces the evaluation results of the LLM-as-a-judge.
The weather-state--text consistency discriminator assigns the highest pass rate ($93.6\%$) to forecasts generated by the \emph{Latents-ft} configuration, outperforming all other configurations.
Interestingly, this exceeds the $89.6\%$ pass rate obtained for the ground-truth variable summaries.
A perfect pass rate on ground-truth summaries is not necessarily expected, as these are derived from AFDs written close to the forecast valid time and may differ from the AI weather model's predicted conditions.
However, the difference may also reflect limitations of the discriminator, and generated forecasts may align more closely with the patterns it has learned to recognize than with the AFD-derived reference summaries.
The pass rate should therefore be interpreted as a measure of learned weather-state--text consistency rather than a direct measure of forecast quality.
Finally, pairing forecasts with mismatched weather states substantially reduces the pass rate across all weather-conditioned configurations, often yielding scores similar to the ground-truth mismatched condition. This further shows that the discriminator is sensitive to inconsistencies between the given weather state and forecast text, whether real or generated AFDs are provided as input.

\section{Discussion}
\label{sec:discussion}
In this final section, we summarize \project{} performance, discuss its limitations, and make suggestions for future work.
\subsection{Summary}
We have presented \project{}, a parameter-efficient framework for coupling the latent representation of an AI weather model directly to a language model.
Our central finding is that an LLM can successfully exploit this latent representation for downstream meteorological reasoning and forecast generation.
Across both temporal and geographic generalization, the latent interface achieves the strongest performance, outperforming interfaces based on selected decoded gridded variables and human-interpretable regional statistics.
This is notable because the latent representation was learned for predicting the atmospheric state rather than explicitly constructed for the downstream language task.
The result therefore suggests that the internal representations learned by AI weather models can provide useful general-purpose interfaces to downstream models, and motivates exploring latent-state coupling for applications beyond forecast-text generation.

We also introduced a new automated approach to evaluating forecast quality, which involved training a discriminator to judge how consistent a text-based forecast is with its corresponding weather state.
This new approach yields results consistent with the ranking of the fine-tuned, weather-conditioned configurations.

The strong performance of the \emph{Statistics} interface provides a second important finding.
A relatively small set of carefully chosen meteorological summaries captures much of the information needed for the tasks studied here, but not all of it: the latent interface consistently achieves stronger predictive performance.
At the same time, the latent representation avoids specifying in advance which variables, statistics, or spatial summaries will be relevant to a downstream task.
Direct learned coupling therefore provides a convenient, extensible interface through which the downstream model can automatically learn which forecast-state components are useful, rather than requiring the interface itself to be hand-crafted for each application.
The frontier-model comparison reinforces the importance of this configuration: despite using a substantially smaller language model, \project{} with \emph{Latents} outperforms the zero-shot frontier model supplied with textual weather statistics on both the MCQ and generation tasks.
\subsection{Limitations}
The primary limitation is that we evaluate generated forecasts using automated metrics rather than expert assessment by meteorologists.
Independent evaluation by meteorologists and experiments covering more regions, variables, and downstream tasks would provide stronger evidence that generated text faithfully represents the provided forecast state.
In addition, although we needed automated evaluation at this scale, we used only a single judge.

Another limitation is that we derive the textual targets from short-range AFDs written close to the forecast valid time, rather than from retrospective expert descriptions of the realized atmosphere.
Forecast errors in these targets therefore introduce label noise.
If such errors are approximately unbiased, their main effect may be to increase the variance of the learned mapping rather than systematically bias it; nevertheless, datasets pairing historical forecasts with retrospective analyses, observations, or expert descriptions of realized weather would provide cleaner supervision and would make it easier to separate errors in the weather forecast from errors introduced by the language interface.

Our experiments also consider only two LLMs for generating responses, Gemma-4-E4B-it and Gemini-3.8-Flash, and use a single AI weather model, Aurora, so further experiments are needed to establish how well the conclusions transfer across model families.
The \emph{Latents} and \emph{Gridded} interfaces also differ in tokenization and information bottleneck: our \emph{Gridded} interface compresses each selected variable into a single projected token, whereas the \emph{Latents} representation is supplied as 256 tokens. The comparison therefore evaluates the complete interface designs rather than isolating the information content of the underlying representations.
The experiments cover only ten forecast regions in the eastern United States and four weather variables.

\subsection{Future work}
An important direction for future work is to evaluate \project{} on more demanding tasks.
The strong performance of the \emph{Statistics} interface suggests that the current tasks can often be addressed using compact regional summaries.
Tasks that require reasoning over information distributed across many variables, spatial locations, or forecast trajectories would provide a stronger test of the benefits of latent representations.

Another promising extension to \project{} is probabilistic forecasting.
In many current probabilistic AI weather models, different stochastic noise realizations produce different forecast trajectories and consequently different latent states.
A single latent realization therefore represents one possible future rather than the full predictive uncertainty of the forecast.
Future architectures could instead construct latent representations that explicitly encode information across an ensemble or predictive distribution, allowing uncertainty to remain available to the downstream language model rather than being collapsed into deterministic summaries before generation.
An important question is then whether an LLM can faithfully interpret this uncertainty and communicate it in calibrated natural language.

\project{} could also support multiple uses of the same underlying forecast state.
Outputs could be tailored to meteorologists, farmers, emergency managers, or individual users with potentially different levels of meteorological expertise.
In addition, forecasts could be used interactively, perhaps in a question-and-answer mode, rather than converted into a fixed product.
The present work does not test such personalization, but the separation between the weather representation and textual query provides a natural architecture for doing so.

It is also possible to extend the learning setup itself.
First, while \project{} currently freezes the pretrained backbones and adapts the language model using parameter-efficient updates, future work could investigate updating a larger fraction or all of the downstream architecture.
Second, training objectives could be extended so that downstream language or reasoning objectives influence the weather representation itself.
Such joint optimization would need to preserve the forecasting accuracy and calibration of the underlying weather model while learning representations that are also useful to downstream tasks.

The forecast state could further be augmented with other sources of Earth-system information.
Observations from satellites, radar, stations, and other sensors could be incorporated through additional learned interfaces, allowing an LLM to combine coherent model predictions with local or rapidly updated observations and to reason explicitly about disagreement between them.
Such components could sit within an agentic system that selects additional observations, forecasts, or specialist tools as required for a particular query.
An important future test is whether interfaces learned from data-rich regions can transfer to new regions, languages, or applications with relatively little local training data.

More broadly, we view \project{} as an initial example of a compositional AI weather system in which specialized learned models communicate directly with one another.
A weather foundation model provides a representation of the evolving Earth system; a language model provides reasoning and communication; and observations and other specialist models can contribute complementary information through learned interfaces.
The longer-term goal is not simply to attach a text generator to a numerical forecast, but to develop systems in which forecasting, uncertainty representation, reasoning, and communication operate as interacting components and can be optimized together.

\section*{Acknowledgments}
This work was initially supported by an EPSRC Prosperity Partnership EP/T005386/1 between Microsoft Research and the University of Cambridge and then by the Horizon Europe grant 101213369 (DVPS) and the EPSRC Probabilistic AI Hub (EP/Y028783/1). 
\newpage
\bibliography{references}
\bibliographystyle{abbrvnat}

\appendix
\setcounter{figure}{0}
\setcounter{table}{0}
\setcounter{equation}{0}
\onecolumn
\renewcommand\thefigure{\thesection.\arabic{figure}} 
\renewcommand\thetable{\thesection.\arabic{table}}
\renewcommand\theequation{\thesection.\arabic{equation}}
\section{Appendix}
\subsection{List of Area Forecast Regions}
\label{app:regions}
\begin{table}[ht]
\centering
\caption{List of regions used for training and testing.}
\label{tbl:region_list}
\begin{tabular}{llc}
\toprule
\textbf{ID} & \textbf{Location} & \textbf{Split} \\
\midrule
OKX & Upton, NY & train / val / test (time) \\
HUN & Huntsville, AL & train / val / test (time) \\
APX & Gaylord, MI & train / val / test (time) \\
MHX & Newport, NC & train / val / test (time) \\
RLX & Charleston, WV & train / val / test (time) \\
CLE & Cleveland, OH & train / val / test (time) \\
BTV & Burlington, VT & train / val / test (time) \\
CAR & Caribou, ME & test (region) \\
IND & Indianapolis, IN & test (region) \\
JAX & Jacksonville, FL & test (region) \\
\bottomrule
\end{tabular}
\end{table}
\newpage
\subsection{Prompts}\label{app:prompts}
\subsubsection{Area Forecast Discussion}
\label{app:summarization_prompt}
\begin{promptbox}[title={Prompt~\thetcbcounter: Area Forecast Discussion Near Term Summarization Prompt}, label={prompt:afd_summary}]
Act as a professional meteorologist and generate a detailed summary of the provided weather report into four categories: temperature, wind, pressure, and humidity. If no information is provided for any of the categories, the summary should say 'None'. Do not summarize anything related to adjustments to previous forecasts or if the forecast is on track. Output in strict JSON format with exactly four top-level keys (temperature, wind, pressure, and humidity) that contain only the summaries. Do not put keys for filename, summary, or model in the JSON file. There should be no descriptions of the task, no explanations, no additional information, no analysis, or thinking included in the JSON file.
\end{promptbox}

\begin{promptbox}[title={Prompt~\thetcbcounter: Example Area Forecast Discussion Summarization}, label={prompt:afd_summary_example}]
Near Term AFD for Huntsville, AL

- Issued at 4:02 AM CST Thu Jan 11, 2018

A deep upper low is moving through TX/OK with a surface low developing out to the east of it this morning. Southerly flow at the mid and upper levels are ushering in plenty of moisture as well as continued isentropic lift. This will keep scattered light rain showers in the forecast for most of the day. The "highest" rain chances look to be in the east with the slightly southeasterly flow at the surface. This warm south-southeasterly flow will push 850MB temps up to 10-11C, warmer than yesterday, and will push highs into the mid to upper 60s, some spots may even hit 70.

Variable Summaries Generated by Gemini-2.5-Flash

Temperature: High temperatures are forecast to reach the mid to upper 60s Fahrenheit, with some locations potentially reaching 70 degrees Fahrenheit. At the 850mb level, temperatures are expected to be 10-11 degrees Celsius, indicating warmer conditions compared to yesterday.

Wind: Southerly flow is observed at the mid and upper levels. At the surface, a slightly south-southeasterly flow, described as warm, is present.

Pressure: A deep upper low-pressure system is moving through Texas and Oklahoma, with a surface low-pressure system developing to its east this morning.

Humidity: Plenty of moisture is being ushered in by southerly flow, contributing to continued isentropic lift.

\end{promptbox}
\newpage
\subsubsection{MCQ task}
\label{app:mcq_prompts}
\begin{promptbox}[title={Prompt~\thetcbcounter: System Prompt for the \textbf{MCQ} Task}, label={prompt:system_mcq}]
You are a meteorological forecast analyst. Your task is to match weather data with the most accurate forecast statement from multiple choices.

CORE PRINCIPLES:
1. Focus on the IMMEDIATE forecast period (next 0-6 hours from current time)
2. Analyze all meteorological parameters together: temperature trends, wind patterns, humidity levels, and pressure changes
3. Output ONLY the letter (A, B, C, or D) WITHOUT providing any explanation
\end{promptbox}
\begin{promptbox}[title={Prompt~\thetcbcounter: User Prompt Instance of the \emph{Latents} baseline for the \textbf{MCQ} Task}, label={prompt:mcq_latents}]
TASK: Select the single best forecast statement matching the weather data.

REGION: CLE - Cleveland, OH
LOCATION (lat, lon): (41.50, 278.31)
CURRENT LOCAL TIME: Friday, 31st of December, 2021 at 19:00

<start_of_weather_data>
<PH> (repeated 256 times)
<end_of_weather_data>
- Variable focus: temperature
 
MULTIPLE-CHOICE OPTIONS:
A) Increasing temperatures are expected through this evening and tonight, with overnight temperatures either remaining steady or rising a couple more degrees. Cold air advection behind the cold front will significantly reduce temperatures, with overnight lows down to the low to mid 30s.
B) Current temperatures are in the middle and upper 20s, falling to low/upper teens overnight. Some higher elevations in northwest PA may see lows in the low teens to single digits by Saturday morning, with wind chill values dropping to -5 to -7F late tonight. Saturday's highs will range from low to mid 20s, with mid to upper teens in northwest PA. Saturday night lows are expected to be in the lower teens to lower single digits. 850mb temperatures over the lake are -10 to -12C.
C) Warming temperatures are expected overnight, reaching low to mid 50s across most of the CWA by Saturday morning. Highs for the Toledo area will occur early Saturday, followed by falling temperatures behind a cold front. Southeastern counties will remain mild for much of the day. A tightly packed thermal gradient near 850mb will show temperatures ranging from -2C to 2C over a narrow corridor. The airmass will cool late Saturday night in NW Ohio, potentially leading to a transition to snow, despite initially warm ground temperatures.
D) Tonight, lows will range from the teens in/near the snowbelt to the upper single digits and lower teens elsewhere. Saturday's daytime highs will reach mainly the mid to upper 30s, with lower 30s in parts of interior northwest PA. Saturday evening, low temperatures will reach the mid 20s to mid 30s, before moderating overnight via warm air advection.
 
OUTPUT ONLY the letter (A, B, C, or D):
\end{promptbox}
\newpage
\begin{promptbox}[title={Prompt~\thetcbcounter: User Prompt Instance of \emph{Statistics} baseline for the \textbf{MCQ} Task}, label={prompt:mcq_stats}]
TASK: Select the single best forecast statement matching the weather data.

REGION: RLX - Charleston, WV
LOCATION (lat, lon): (38.35, 278.37)
CURRENT LOCAL TIME: Wednesday, 27th of April, 2022 at 13:00

Weather Data:
Format: - Local timestamp | Temperature | Wind | Pressure | Humidity
- Wednesday, 27th of April, 2022 at 01:00 | 42 F | 7 mph @ NorthWest | 1024 hPa | 69% 
- Thursday, 28th of April, 2022 at 01:00 | 40 F | 6 mph @ North | 1025 hPa | 69% 
- Thursday, 28th of April, 2022 at 13:00 | 55 F | 5 mph @ North | 1025 hPa | 36% 

CRITICAL ANALYSIS:
- Current condition: Wednesday, 27th of April, 2022 at 13:00 | 52 F | 13 mph @ NorthWest | 1024 hPa | 41% 
- Variable focus: temperature

MULTIPLE-CHOICE OPTIONS:
A) Warmer temperatures are expected, preventing a significant fall in temperatures area-wide.
B) Tonight, temperatures will fall below freezing across the northern half of the area, while the southern areas will see temperatures in the upper 30s. Highs on Thursday are expected to reach the 60s, with northern West Virginia mountains experiencing mid-40s. Frost Advisories and Freeze Warnings are in effect for parts of the Middle Ohio Valley and most of West Virginia tonight into Thursday morning.
C) Temperatures will remain mild tonight.
D) Temperatures are expected to be near normal.

OUTPUT ONLY the letter (A, B, C, or D):
\end{promptbox}
\subsubsection{Generation task}
\label{app:generation_prompts}
\begin{promptbox}[title={Prompt~\thetcbcounter: System Prompt for the \textbf{Generation} Task}, label={prompt:system_gen}]
You are an expert meteorologist. Your task is to generate a near-term forecast for a weather variable (either temperature, pressure, humidity, or wind) for the specified date, time, and location, based on the supplied embedded weather data.

FORECAST RULES:
1. Length: The forecast must be descriptive, strictly between one and three sentences.
2. Numerical Data: You must include precise numerical data or numerical ranges with units derived from the weather data.
3. Trending Information: You should state any near-term trend of the variable over the next 6 hours.
4. Meteorological Cause: Where possible, provide a brief cause or explanation for the weather data and trend.
5. Output Format: Provide the forecast in the exact JSON structure requested.
\end{promptbox}
\newpage
\begin{promptbox}[title={Prompt~\thetcbcounter: User Prompt Instance of the \emph{Latents} baseline for the \textbf{Generation} Task}, label={prompt:gen_latents}]
<request>
  <task>Generate a near-term forecast for the specified weather variable at the specified date, time, and location using the supplied weather data.</task>
  <variable>temperature</variable>
  <location>
    <region>BTV - Burlington, VT</region>
    <coordinates lat="44.48" lon="286.79"/>
  </location> 
  <date_and_time>Thursday, 3rd of February, 2022 at 12:00</date_and_time>
  <weather_data>
    <semantic_context>The following block contains a continuous vector projection representing atmospheric state variables for the specified region and time.</semantic_context>
    <latents>
      <PH> (repeated 256 times)
    </latents>
  </weather_data>
</request>

Generate the forecast following the system rules and format the output as the following JSON object:
{
  "variable": "temperature",
  "forecast": "[Your forecast text here]"
}
\end{promptbox}
\newpage
\begin{promptbox}[title={Prompt~\thetcbcounter: User Prompt Instance of the \emph{Statistics} baseline for the \textbf{Generation} Task}, label={prompt:gen_stats}]
<request>
  <task>Generate a near-term forecast for the specified weather variable at the specified 
  date, time, and location using the supplied weather data.
  </task>
  <variable>temperature</variable>
  <location>
    <region>Newport, NC</region>
    <coordinates lat="34.72" lon="283.27"/>
  </location> 
  <date_and_time>Wednesday, 5th of October, 2022 at 06:00</date_and_time>
  <weather_data>
    <aurora_stats>
      <format>Local timestamp | Temperature | Wind | Pressure | Humidity</format>
      <series>
        - Tuesday, 4th of October, 2022 at 18:00 | 62 F | 12 mph @ NorthWest | 1015 hPa | 53 % 
        - Wednesday, 5th of October, 2022 at 18:00 | 66 F | 9 mph @ NorthWest | 1015 hPa | 59 % 
        - Thursday, 6th of October, 2022 at 06:00 | 62 F | 5 mph @ NorthWest | 1017 hPa | 77 % 
      </series>
      <current_condition>Wednesday, 5th of October, 2022 at 06:00 | 59 F | 11 mph @ NorthWest 
                                                                         | 1014 hPa | 62 % 
      </current_condition>
    </aurora_stats>
  </weather_data>
</request>

Generate the forecast following the system rules and format the output as the following JSON object:
{
  "variable": "temperature",
  "forecast": "[Your forecast text here]"
}
\end{promptbox}
\newpage
\subsubsection{LLM-as-a-Judge}
\label{app:judge_prompt}
\begin{promptbox}[title={Prompt~\thetcbcounter: System Prompt for the Evaluation of the \textbf{Generation} Task}, label={prompt:system_llm_as_a_judge}]
You are an expert meteorologist. Given two near-term weather forecast statements, your task is to score how well they capture the same essential meteorological information. In particular, you need to rate how similar and consistent the two statements are regarding the provided Focus Variable.

Key Principles:
- Focus on meteorological equivalence: Compare the content of the responses based upon the weather event details and characteristics rather than the exact times or locations described.
- Numerical comparability: Consider whether numerical values are similar and describe the same practical condition.
- Practical interpretation: Ask yourself: Would a meteorologist interpret these two statements as describing the same conditions? If yes, score high.
- Do not over-penalize minor differences: Variations in phrasing, relative versus absolute perspectives, or minor precision gaps should not lower scores if the essential meaning is consistent.
- Do not over-penalize based on the differences in length of one response versus the other. It is fine that one response is longer than the other as long as the two statements are consistent with each other.

Scoring Guidelines (1-7 Scale):
- 7 (Almost Identical): Responses describe the exact same phenomena with the same characteristics and numerical values. Practically identical forecast implications.
- 6 (Very Strong Alignment): Statements describe similar conditions with only slight differences. Same general trend or pattern, and numerical ranges overlap significantly.
- 5 (Strong Alignment): High alignment and consistency with comparable intensity (e.g., wind direction within a quadrant, temperature within 5 degrees). Practical forecast implications are very similar.
- 4 (Moderate Alignment): Statements share some common elements but differ in important details or magnitudes (e.g., wind direction off by a quadrant, temperature off by up to 10 degrees).
- 3 (Weak-Moderate Alignment): Partially overlapping information with notable gaps. Similar enough to be related but different enough to matter practically.
- 2 (Poor Alignment): Statements describe different aspects or characteristics. Different contexts, minimal practical overlap, or numerical differences are considerable (e.g., wind direction/strength considerably off, temperature difference beyond 15 degrees).
- 1 (No Alignment): Statements are inconsistent with each  other and describe completely different, unrelated, or contradictory weather phenomena (e.g., "gusty" vs "calm" winds, "surface high" vs "low pressure").
\end{promptbox}
\newpage
\begin{promptbox}[title={Prompt~\thetcbcounter: User Prompt Instance for the Evaluation of the \textbf{Generation} Task}, label={prompt:eval_gen}]
Evaluate the consistency of the following two forecast statements based on this specific variable:
<focus_variable>temperature</focus_variable>

<statement_1>
Overnight lows are expected to be in the mid 20s to lower 30s. Tuesday's highs will be in the upper 30s to mid 40s, with lows Tuesday night in the mid 20s to lower 30s.
</statement_1>

<statement_2>
Well below normal temperatures are expected through Tuesday night. Wind chills will be near zero for the Monday night/Tuesday morning commute. Highs on Tuesday will be in the lower 20s to lower 30s, remaining below normal. Lows Tuesday night will generally be in the teens, with single digits in the northern Adirondacks and far northeast Vermont.
</statement_2>

Follow the system rules and format the output as the following JSON object:
{
  "score": [Integer between 1 and 7],
  "reasoning": "[Provide a 1-2 sentence technical summary]"
}
\end{promptbox}
\subsubsection{Weather-State--Text Consistency Discriminator}
\label{app:binary_eval_prompt}
\begin{promptbox}[title={Prompt~\thetcbcounter: System Prompt for the Binary Evaluator of the \textbf{Generation} Task}, label={prompt:system_binary_eval_gen}]
You are a meteorological forecast analyst. Your task is to decide whether a forecast statement accurately matches the weather data.

CORE PRINCIPLES:
1. Focus on the IMMEDIATE forecast period (next 0-6 hours from current time)
2. Analyze all meteorological parameters together: temperature trends, wind patterns, humidity levels, and pressure changes
3. Output ONLY 1 (if the statement matches the data) or 0 (if it does not) WITHOUT providing any explanation
\end{promptbox}
\begin{promptbox}[title={Prompt~\thetcbcounter: User Prompt for the Binary Evaluator of the \textbf{Generation} Task (\emph{Latents-ft})}, label={prompt:binary_eval_gen_latents}]
TASK: Decide whether the forecast statement accurately matches the weather data.

REGION: RLX - Charleston, WV
LOCATION (lat, lon): (38.35, 278.37)
CURRENT LOCAL TIME: Saturday, 14th of May, 2022 at 13:00

<start_of_weather_data>
<PH> (repeated 256 times)
<end_of_weather_data>
- Variable focus: temperature

FORECAST STATEMENT:
Diurnal heating will contribute to shower and thunderstorm development through late Saturday evening and again on Sunday.

OUTPUT ONLY 1 (matches) or 0 (does not match):
\end{promptbox}

\subsection{Weather State Details}
\label{app:weather_state_details}
\paragraph{Gridded-ft.}The \emph{Gridded-ft} configuration represents the weather state using a set of 2D weather-variable fields.
Each example is represented by a tensor
$\mathbf{X} \in \mathbb{R}^{T\times V \times H_g \times W_g}$, where $T=|\mathcal{T}_t|=4$ is the number of input times from $\mathcal{T}_t$, $V_g = 5$ is the number of weather variables (\texttt{2m\_temperature, 10m\_u\_component\_of\_wind, 10m\_v\_component\_of\_wind, mean\_sea\_level\_pressure, specific\_humidity}), and $H_g = W_g = 16$ are the height and width of the regional grid. Thus, each example has shape $[T, V_g, H_g, W_g] = [4,5,16,16]$.
For each weather variable, we flatten the time and grid dimensions. Since $T H_g W_g = 4\times16\times16 = 1024$, the resulting representation has shape $[V_g,T H_g W_g]=[5, 1024]$. Each of the five vectors is projected into the language-model embedding space, producing one embedding per weather variable.
These embeddings replace the embeddings at five designated \textlangle\textit{PH}\textrangle~placeholder positions in the input sequence. The placeholder tokens therefore specify where the projected weather-state vectors are inserted; they do not themselves encode meteorological information.

\paragraph{Latents-ft.}
The \emph{Latents-ft} configuration uses internal representations extracted from the Aurora~\citep{bodnar2025foundation} AI weather model before its predicted weather state is decoded into individual weather-variable fields. For each of the four input times in $\mathcal{T}_t$, Aurora produces a latent tensor with dimensions corresponding to the number of atmospheric levels, height, width, and latent feature embedding size.
The complete latent representation is $\mathbf{Z} \in \mathbb{R}^{T\times A\times H_\ell \times W_\ell \times E}$, where $A=4$ is the number of atmospheric levels, $H_\ell = W_\ell = 4$ are the latent grid dimensions, and $E=1024$ is the latent feature dimension. The latent spatial dimensions are smaller than the corresponding gridded-data dimensions, \(H_g=W_g=16\), because the Aurora latent representation has a spatial resolution of \(1.0^\circ\), whereas the decoded gridded fields have a resolution of \(0.25^\circ\). Consequently, cropping the same \(4^\circ\times4^\circ\) geographic region yields a \(4\times4\) latent grid but a \(16\times16\) decoded weather grid. Therefore, $\mathbf{Z} \in \mathbb{R}^{4\times4\times4\times4\times1024}$. We flatten the time, level, and grid dimensions while preserving the latent feature dimension; for a batch of size $B$, this produces a tensor of shape $[B, T A H_\ell W_\ell, E]=[B, 256, 1024]$. The resulting $256$ latent vectors are projected into the language-model embedding space and inserted at $256$ \textlangle\textit{PH}\textrangle~placeholder positions in the input sequence.

In contrast to the \emph{Statistics-ft} configuration, which provides a predefined set of human-interpretable variable summaries, and the \emph{Gridded-ft} configuration, which provides selected decoded weather variables, the \emph{Latents-ft} configuration provides internal AI forecasting model representations. These representations may encode information distributed across the weather state learned by the forecasting model, including information that is not explicitly retained in the selected decoded variables or their regional summaries.

\subsection{Optimization details}
\label{app:optim_details}
We use Gemma-4-E4B-it~\citep{deepmind2026gemma4} as the language-model backbone for all trained configurations and Gemma-4 0-shot baselines. We also evaluate Gemini-3.8-Flash~\citep{gemini38flash2026} as a 0-shot frontier-model baseline; we train no parameters for this configuration. For the fine-tuned Gemma-4-E4B-it configurations, the backbone parameters remain frozen. Task adaptation uses rank-16 LoRA parameters and, for configurations with continuous weather-state inputs, the corresponding projector. For the Latents-ft and Gridded-ft configurations, rank-16 LoRA adapters for the language model of Gemma-4-E4B-it and the projector account for $37{,}502{,}976$ trainable parameters out of $7{,}978{,}603{,}808$ total parameters ($0.47\%$).

For both tasks, we optimize the trainable parameters using AdamW with a learning rate schedule with linear warm-up followed by cosine decay, and an effective batch size of 32. For the MCQ task, we use a learning rate of $10^{-4}$ for the first training stage and $5 \times 10^{-5}$ thereafter. For the generation task all the models are fine-tuned with a learning rate of $10^{-4}$. We apply a weight decay of $10^{-3}$ to the projector parameters and no weight decay to the remaining trainable parameters. For the MCQ task, we use a two-stage training procedure: each configuration is first trained for three epochs on the easier distractors, then fine-tuned for one epoch on the strict distractors; the two-stage procedure comprises $88{,}202$ updates, $67{,}093$ and $21{,}109$ updates for the first and second stages, respectively. We apply the same procedure to the rollout-horizon and training-set-size ablations, restricting both stages to data from the corresponding horizon or training period. The weather-state--text consistency discriminator is trained using the same two-stage procedure, with the MCQ task reformulated as binary classification. For the generation task, each configuration is trained for fifteen epochs, totaling $104,205$ updates; for the generation task we randomly sample one of the four variables of each schema for each, hence the lower number of updates per epoch.

All fine-tuning experiments are conducted on a Linux server with NVIDIA RTX PRO 6000 Blackwell GPUs, each with 96\,GB of VRAM. Training and evaluating \emph{Latents-ft} for the MCQ task takes approximately 43 wall-clock hours, while training and evaluating one generation model, including LLM-as-a-judge evaluation, takes approximately 57 wall-clock hours. Both use four GPUs, a per-GPU batch size of 2, and four gradient-accumulation steps, giving an effective batch size of 32. 

\newpage
\subsection{Additional MCQ Results}
\label{app:extra_mcq_results}
\cref{tbl:mcq_results} reports 1-day accuracy for every configuration (\cref{fig:mcq_results_bars,fig:gemini_gemma_latents_comparison}). \cref{tbl:mcq_rollout} reports accuracy by rollout horizon (\cref{fig:mcq_rollout}).
\begin{table}[!ht]
    \centering
    \begin{threeparttable}
        \caption{Accuracy (\%) on the MCQ task. All configurations use either a fine-tuned (``-ft'') or pretrained (``-0'') base LLM, except for No-Weather-0-F and Statistics-0-F, which use a frontier model (Gemini-3.8-Flash). The results are based on 1-day rollouts. 
        Best result per column in \textbf{bold}.}
        \label{tbl:mcq_results}
        \begin{tabular}{lcc}
            \toprule
            \textbf{Baseline}  & \textbf{Time Split} & \textbf{Region Split} \\
            \midrule
            No-Weather-0-F & $46.2$ & -- \\
            No-Weather-0 & $23.8$ & $23.5$ \\ 
            No-Weather-ft & $31.8$ & $31.1$ \\
            Statistics-0-F & $63.2$ & -- \\
            Statistics-0 & $32.4$ & $30.4$ \\
            Statistics-ft & $81.2$ & $75.7$ \\
            Gridded-ft & $75.7$ & $68.4$ \\
            Latents-ft & $\mathbf{85.0}$ & $\mathbf{80.6}$ \\
            \bottomrule
        \end{tabular}
    \end{threeparttable}
\end{table}

\begin{table}[!ht]
    \centering
    \begin{threeparttable}
        \caption{Accuracy (\%) for the MCQ task as a function of rollout horizon. A separate model is trained for each input configuration and rollout horizon using the two-stage MCQ training procedure, with both stages restricted to data from the corresponding horizon. Results are reported for a single random seed. Best result per column in \textbf{bold}.}
        \label{tbl:mcq_rollout}
        \setlength{\tabcolsep}{5pt}
        \begin{tabular}{l cccc cccc}
            \toprule
            & \multicolumn{4}{c}{\textbf{Time Split}}
            & \multicolumn{4}{c}{\textbf{Region Split}} \\
            \cmidrule(lr){2-5} \cmidrule(lr){6-9}
            \textbf{Baseline / Rollout horizon (days)}
            & 1 & 3 & 5 & 7
            & 1 & 3 & 5 & 7 \\
            \midrule
            No-Weather-0    & $23.8$ & $23.8$ & $23.8$ & $23.8$ & $23.5$ & $23.5$ & $23.5$ & $23.5$ \\ 
            No-Weather-ft    & $31.8$ & $31.2$ & $30.6$ & $32.1$ & $31.1$ & $30.8$ & $29.3$ & $29.9$ \\
            Statistics-0    & $32.4$ & $31.7$ & $30.3$ & $28.0$ & $30.4$ & $30.2$ & $28.6$ & $26.4$ \\
            Statistics-ft    & $81.2$ & $76.6$ & $62.9$ & $41.3$ & $75.7$ & $72.0$ & $57.6$ & $37.4$ \\
            Gridded-ft  & $75.7$ & $71.6$ & $59.3$ & $40.8$ & $68.4$ & $65.3$ & $54.1$ & $37.6$ \\
            Latents-ft & $\mathbf{85.0}$ & $\mathbf{79.9}$ & $\mathbf{65.6}$ & $\mathbf{48.8}$ & $\mathbf{80.6}$ & $\mathbf{76.1}$ & $\mathbf{61.5}$ & $\mathbf{45.2}$ \\
            \bottomrule
        \end{tabular}
    \end{threeparttable}
\end{table}

\newpage
\subsection{Additional Generation Results}
\begin{figure*}[h]
    \centering
    \begin{tikzpicture}
        \begin{axis}[
            xbar stacked,
            xmin=0,
            xmax=100,
            ymin=-0.55,
            ymax=5.55,
            ytick={0,1,2,3,4,5},
            yticklabels={
                Latents-ft,
                Gridded-ft,
                Statistics-ft,
                Statistics-0,
                No-Weather-ft,
                No-Weather-0
            },
            xlabel={Score distribution (\%)},
            xtick={0,10,20,30,40,50,60,70,80,90,100},
            width=0.78\linewidth,
            height=7.0cm,
            bar width=15pt,
            clip=false,
            legend style={
                at={(0.5,-0.20)},
                anchor=north,
                legend columns=7,
                draw=none
            },
            cycle list={
                {fill=red!60},
                {fill=orange!60},
                {fill=yellow!60},
                {fill=gray!30},
                {fill=cyan!40},
                {fill=blue!50},
                {fill=blue!80}
            }
        ]


        \addplot coordinates {
            (8.1,0)
            (11.6,1)
            (9.5,2)
            (15.0,3)
            (31.9,4)
            (34.0,5)
        };

        \addplot coordinates {
            (6.8,0)
            (10.7,1)
            (8.8,2)
            (16.1,3)
            (14.9,4)
            (23.3,5)
        };

        \addplot coordinates {
            (10.5,0)
            (12.5,1)
            (10.8,2)
            (14.0,3)
            (13.3,4)
            (14.3,5)
        };

        \addplot coordinates {
            (9.7,0)
            (10.5,1)
            (10.3,2)
            (9.7,3)
            (8.8,4)
            (7.7,5)
        };

        \addplot coordinates {
            (15.7,0)
            (14.4,1)
            (16.3,2)
            (17.9,3)
            (10.1,4)
            (11.4,5)
        };

        \addplot coordinates {
            (40.5,0)
            (33.4,1)
            (37.2,2)
            (27.1,3)
            (18.5,4)
            (9.4,5)
        };

        \addplot coordinates {
            (8.6,0)
            (6.8,1)
            (7.1,2)
            (0.2,3)
            (2.5,4)
            (0.04,5)
        };

        \node[
            anchor=south west,
            font=\small\bfseries
        ] at (axis cs:100,5.35)
        {Scores 6 or 7};

        \node[anchor=west, font=\small\bfseries] at (axis cs:103,0) {49.1\%};
        \node[anchor=west, font=\small]          at (axis cs:103,1) {40.2\%};
        \node[anchor=west, font=\small]          at (axis cs:103,2) {44.3\%};
        \node[anchor=west, font=\small]          at (axis cs:103,3) {27.3\%};
        \node[anchor=west, font=\small]          at (axis cs:103,4) {22.0\%};
        \node[anchor=west, font=\small]          at (axis cs:103,5) {9.4\%};

        \legend{1, 2, 3, 4, 5, 6, 7}

        \end{axis}
    \end{tikzpicture}
    \caption{
        \textbf{Generation Score Distributions on the Region Split.}
        Distribution of LLM-as-a-judge scores across the six generation
        configurations on the \textit{region}-split test set using
        \textit{1-day} rollouts. Values on the right report the percentage
        of generations receiving high scores (6 or 7). All configurations use either a fine-tuned or pretrained (-0 suffix) base LLM.
    }
    \label{fig:score_distribution_1d_region}
\end{figure*}
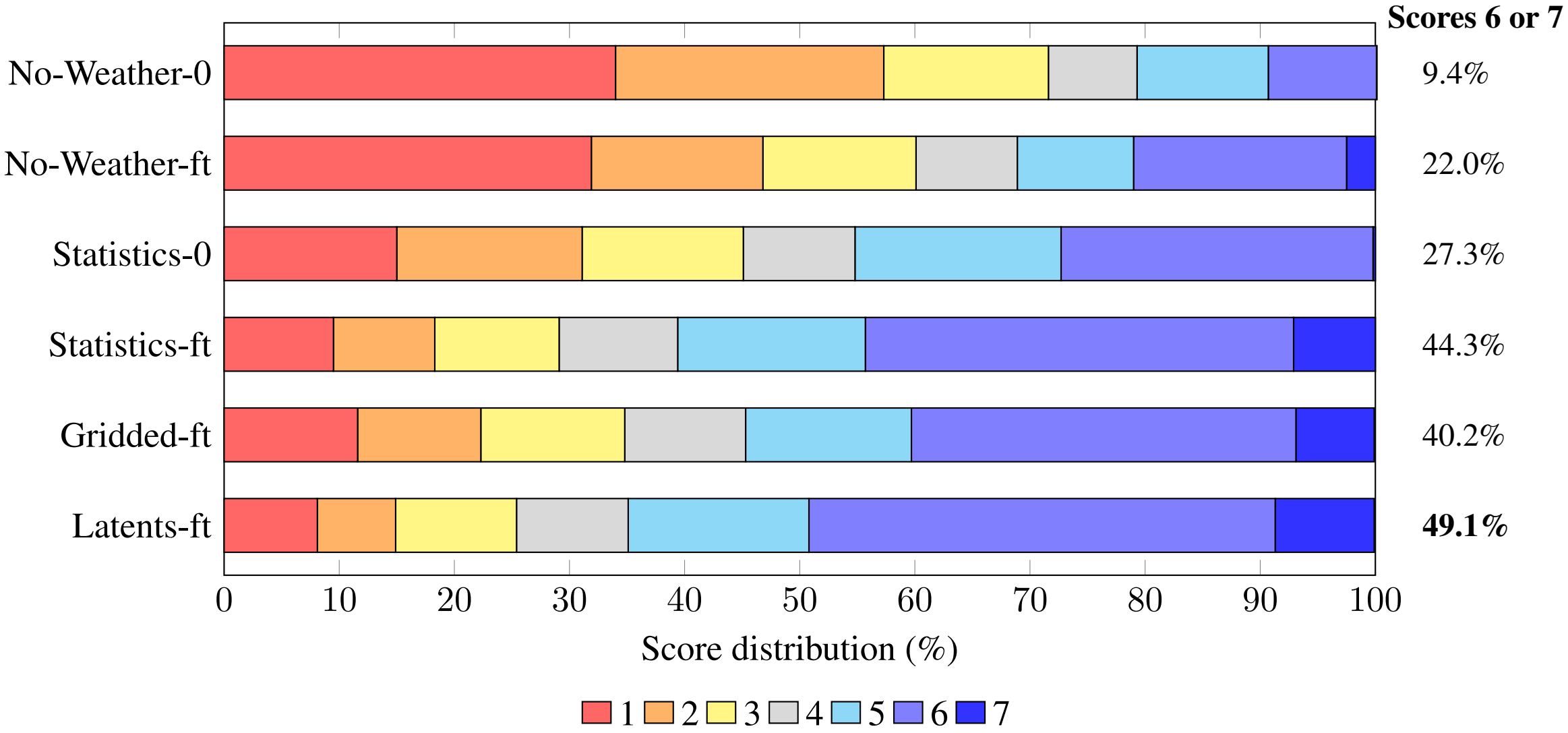

\cref{fig:score_distribution_1d_region} shows the score distributions on the region split. Latents-ft attains the highest percentage of generations receiving scores of 6 or 7, following the same pattern as in~\cref{fig:score_distribution_1d}.

\end{document}